%% file: main.tex
\documentclass[10pt,twocolumn,letterpaper]{article}

\usepackage[pagenumbers]{cvpr}

\input{preamble}
\usepackage{placeins}

\definecolor{cvprblue}{rgb}{0.21,0.49,0.74}
\usepackage[pagebackref,breaklinks,colorlinks,allcolors=cvprblue]{hyperref}
\usepackage{algorithm}
\usepackage{algpseudocode}
\def\confName{CVPR}
\def\confYear{2027}

\title{Unlocking the High-Noise Regime for Faithful Real-Image Recoloring}
\author{%
    \textbf{Yuntong Li, Hengxing Liu, Hainuo Wang, Xiaojie Guo}\thanks{Corresponding author.}\\
    College of Intelligence and Computing, Tianjin University, Tianjin 300350, China\\
    {\small\ttfamily lytong@tju.edu.cn, chrisliu.jz@gmail.com,}\\
    {\small\ttfamily hainuo@tju.edu.cn, xj.max.guo@gmail.com}
}
\hypersetup{
    pdftitle={Unlocking the High-Noise Regime for Faithful Real-Image Recoloring},
    pdfauthor={Yuntong Li, Hengxing Liu, Hainuo Wang, Xiaojie Guo}
}
\makeatletter
\g@addto@macro\@maketitle{%
    \noindent
    \begin{minipage}{\textwidth}
        \centering
        \includegraphics[width=\linewidth]{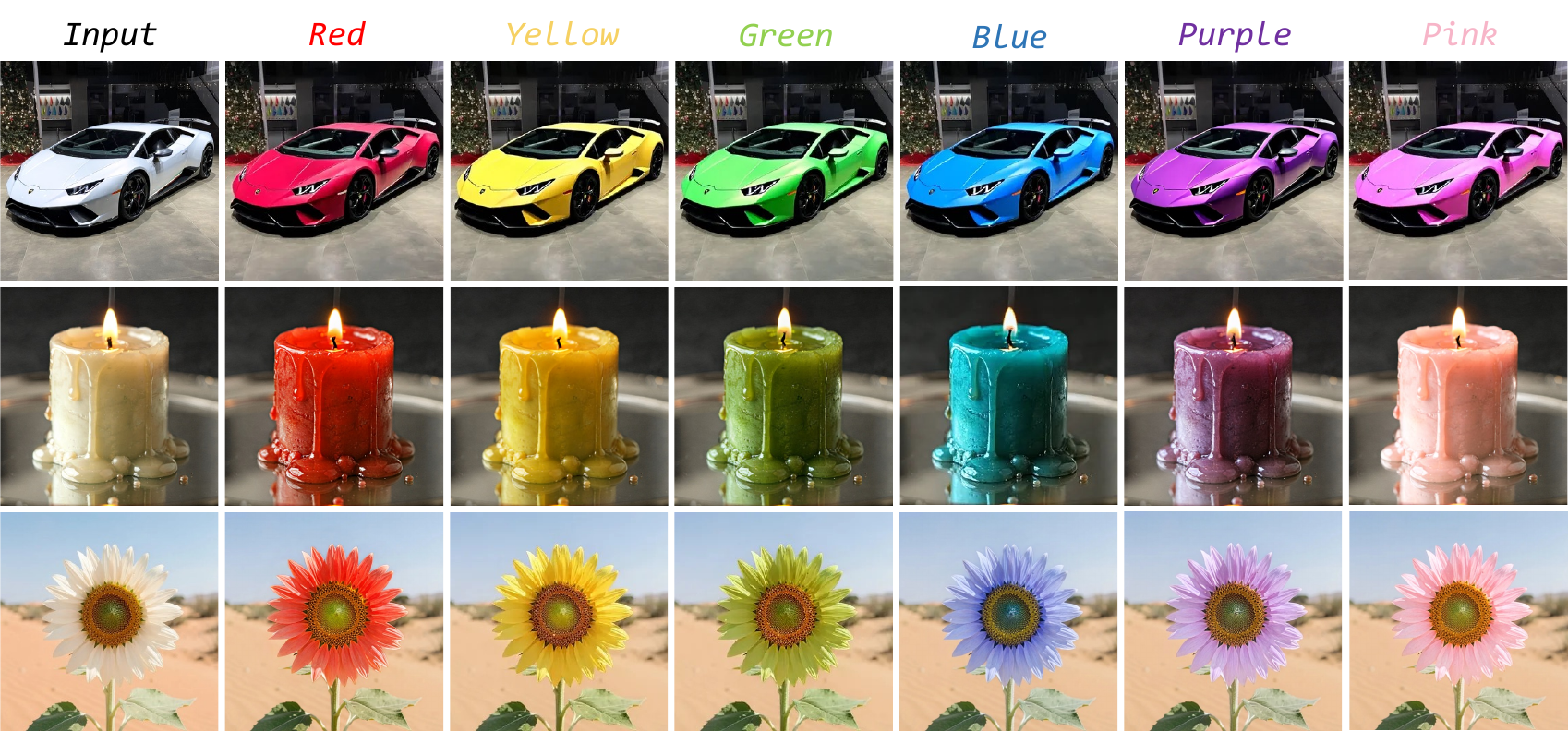}
        \captionof{figure}{
            \textbf{RecolorFlow} recolors objects without additional
            training or image inversion.
            The examples demonstrate diverse color changes while
            preserving object structure and material appearance,
            including fine fur texture, reflections on car surfaces,
            and petal details.
            The first column shows the input images.
            The remaining columns show recoloring results for the
            target colors indicated above.
        }
        \label{fig:teaser}
    \end{minipage}
    \par\vspace{1em}
}
\makeatother
\begin{document}
\maketitle
% Hide main-paper entries from the contents.
\addtocontents{toc}{\protect\setcounter{tocdepth}{-1}}

\input{sec/0_abstract}    
\input{sec/1_intro}
\input{sec/2_related_work}

\input{sec/3_analysis}
\input{sec/4_method}
\input{sec/5_experiments}
\input{sec/6_conclusion}

{
    \small
    \bibliographystyle{ieeenat_fullname}
    \bibliography{main}
}
\clearpage
\input{sec/X_suppl}

\end{document}

%% file: preamble.tex
\usepackage{pifont}
\usepackage{colortbl}
\usepackage{multirow}
\definecolor{checkgreen}{RGB}{0, 170, 80}
\definecolor{crossred}{RGB}{235, 50, 40}

\newcommand{\yesmark}{{\color{checkgreen}\ding{51}}}
\newcommand{\nomark}{{\color{crossred}\ding{55}}}

%% file: sec/0_abstract.tex
\begin{abstract}
Recoloring real images requires effective color changes while preserving object structure, texture, and material appearance. 
Training-free differential editing methods like FlowEdit can achieve more complete color changes in high-noise regime, but struggle to preserve consistency with the source image. 
To address this challenge, we reinterpret differential editing methods as target generation with an implicit source correction, revealing its role in preserving source image details. 
Building on this finding, we propose \textbf{RecolorFlow}, the first training-free and inversion-free method for real image recoloring. 
RecolorFlow retains the source correction and shares spatial attention from the source branch with the target branch to preserve attributes that should remain unchanged. This enables effective and fidelity recoloring in the high-noise regime. 
In addition, we use intermediate features to obtain a coarse object mask, restricting edits to the target region. 
We also construct \textbf{Recolor-Bench}, which covers diverse objects and scenes, to evaluate recoloring effectiveness and content preservation. 
Experiments demonstrate that RecolorFlow achieves effective recoloring while maintaining content consistency. The code and benchmark will be released at \url{https://github.com/Liyuntong123/RecolorFlow}.
\end{abstract}

%% file: sec/1_intro.tex
\section{Introduction}
\label{sec:intro}
Recoloring real images aims to change the color of a selected object while preserving its shape, texture, material appearance, and surrounding content. 
Traditional methods provide interactive control through appearance based edit propagation~\cite{an2008appprop} and palette mapping~\cite{chang2015palette}. 
These methods offer precise color control, but selective recoloring in complex real images may still require careful region selection and manual adjustment.
Pretrained text to image models provide semantic priors for specifying objects and colors through text. Their priors help synthesize color changes consistent with material and illumination, 
motivating recoloring without additional training.

\begin{figure}[t]
    \centering
    \includegraphics[width=\linewidth]{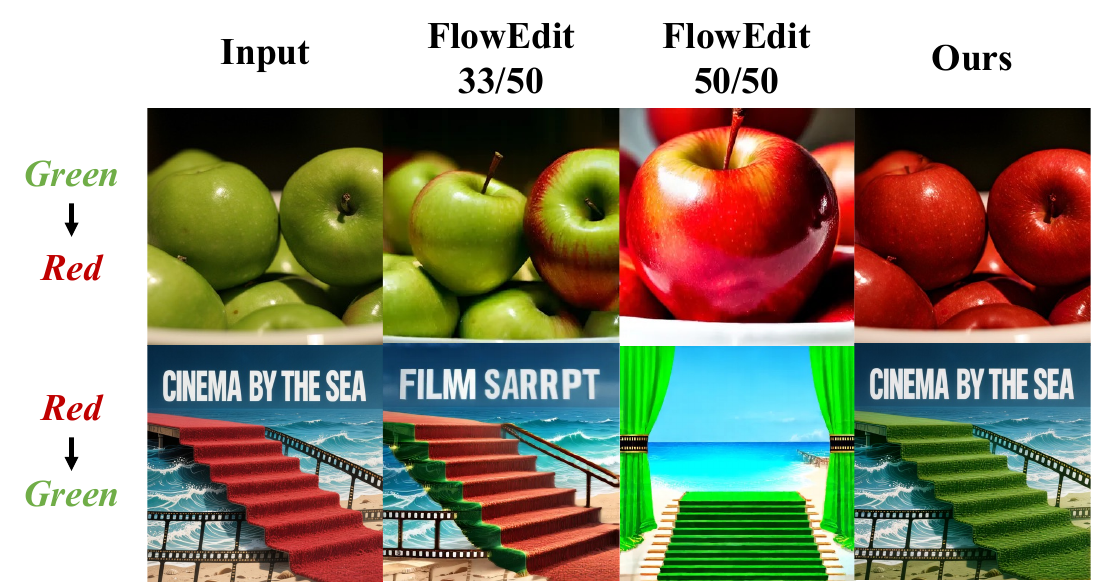}
    \caption{
        Effect of the editing interval on recoloring.
        FlowEdit using the final 33 of 50 steps produces
        incomplete color changes, while using all 50 steps
        strengthens recoloring but alters the source structure.
        RecolorFlow uses the full schedule while better preserving
        the source content.
    }
    \label{fig:recolor_tradeoff}
\end{figure}

However, we observe that training-free differential editing methods such as FlowEdit can struggle to fully realize the requested color change~\cite{kulikov_flowedit_2025,kim2026flowalign,endo2026flowslider}. 
To preserve consistency with the source image, it starts
editing in an intermediate-noise regime by default.
Prior studies show that low-frequency content, including color, 
is closely associated with the early, high-noise regime of denoising, while the later, low-noise regime tends to refine
high-frequency details~\cite{freediff2024}. 
These findings motivate us to apply such editing methods in the high-noise regime. 
However, as shown in Fig.~\ref{fig:recolor_tradeoff},
including this regime strengthens recoloring but can alter
object structure and texture.

To understand why preserving non-color attributes is
challenging in the high-noise regime, we revisit how
differential editing methods update the image using the difference between
source and target velocity predictions.
As illustrated in Fig.~\ref{fig:flowedit_views}(b) and (c),
we reinterpret this process as generation in which the
source and target branches share the same source correction
and noise sample at each step.
The source correction $r_i$, shown by the purple arrow in
Fig.~\ref{fig:flowedit_views}(c), compensates for the
deviation of the predicted source velocity from the
reference velocity along the path connecting the source
image and noise.
It helps preserve source-specific details, but does not
guarantee that editing changes only the desired color.
In the high-noise regime, unwanted changes to structure
and texture can still occur.

To address this issue, we combine source correction with
spatial attention sharing to constrain the editing process, 
preserving source details during high-noise recoloring.
Specifically,  we introduce \textbf{RecolorFlow}, the first method for real image recoloring that requires neither additional training nor image inversion. 
RecolorFlow shares spatial attention from the source branch
to the target branch while retaining the target branch's
own value features.
This encourages the source and target branches to organize
spatial information similarly.
When the source velocity is subtracted from the target
velocity, similar spatial changes in the two predictions
tend to cancel.
This helps preserve the source structure while allowing the
requested color change.
Attention sharing modifies only the target branch,
leaving the source branch and its velocity prediction
unchanged.
The source correction is therefore retained and continues
to provide source-specific information that helps preserve
image details during editing.
We further derive an object mask from intermediate features
to restrict the updates to the intended region.
With these operations, RecolorFlow can exploit the
high-noise regime for stronger recoloring while preserving
source structure and texture.

To support evaluation of real image recoloring,
we introduce \textbf{Recolor-Bench}, constructed from real
photographs and generated images across diverse objects
and scenes.
It contains 228 images and 667 recoloring tasks covering 13 target color categories.
Each task specifies an object or part to be recolored and
is paired with one or more target colors, enabling the
evaluation of different color changes on the same source.
% To support systematic evaluation, we introduce
% \textbf{Recolor-Bench}, which covers diverse objects and
% scenes for assessing recoloring and content preservation.

In summary, we make the following contributions:
\begin{itemize}
    \item We reinterpret differential editing methods from the perspective of target generation, revealing how source correction helps preserve details.
    \item We propose \textbf{RecolorFlow}, the first training-free and inversion-free framework that retains source correction and incorporates spatial attention sharing to enable faithful recoloring of real images in the high-noise regime.
    \item We introduce \textbf{Recolor-Bench}, a benchmark comprising real-world and generated images for jointly evaluating recoloring effectiveness and source content preservation.
\end{itemize}

%% file: sec/2_related_work.tex
\section{Related Work}
\label{sec:related work}
\begin{figure*}[t]
    \centering
    \includegraphics[width=\textwidth]{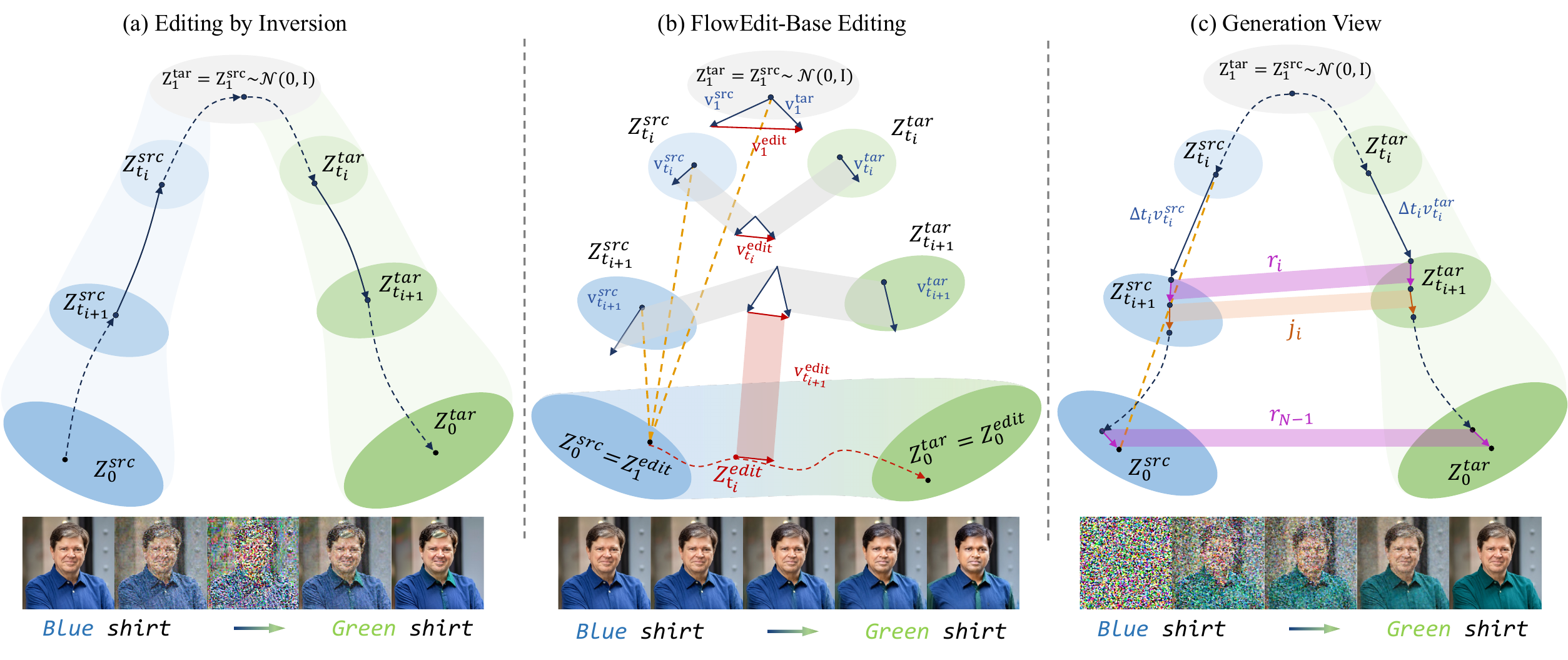}
    \caption{Inversion and two views of differential editing.
    (a) Editing by inversion follows a source trajectory toward noise and a target trajectory back to image space.
    (b) FlowEdit constructs paired noisy queries and applies their velocity difference to an editing state.
    The blue and green query points correspond to $Z_{t_i}^{\mathrm{src}}$ and $Z_{t_i}^{\mathrm{tar}}$, while the red editing path represents $Z_{t_i}^{\mathrm{edit}}$.
    (c) The same update can be expressed in target query coordinates as a target generation step with a source correction and a change of noise coordinates.
    Arrows represent finite step displacements; the geometry is schematic.}
    \label{fig:flowedit_views}
\end{figure*}

\subsection{Traditional Image Recoloring}
Traditional methods recolor images by propagating sparse edits according to appearance similarity~\cite{an2008appprop} or mapping palette changes to image pixels~\cite{chang2015palette}.
Although these methods can preserve fine detail, appearance similarity alone does not distinguish the target object from unrelated regions with similar colors.
Selective recoloring in complex scenes may therefore require additional region selection and manual color adjustment.
\subsection{Training-Free Image Editing}
Training-free editing methods adapt pretrained generative
models at inference time.
One line of work controls the generation process using
source attention maps or intermediate features.
Prompt-to-Prompt~\cite{hertz_prompt--prompt_2022} manipulates
cross attention, while other methods control self attention
or features to preserve source content
~\cite{tumanyan2023pnp,cao2023masactrl,yin2025consistedit,liu2024towards}.
For generated images, these features can be obtained from
the original generation process.
For real images, these methods typically use inversion to
approximate a source trajectory and recover the corresponding
features.
Inversion-free methods instead edit real images without
first recovering a source trajectory.
FlowEdit~\cite{kulikov_flowedit_2025} updates an editing
state using the difference between source and target
velocity predictions, while subsequent methods further
regulate the editing trajectory or control the updates
through feature interaction and spatial masks
~\cite{endo2026flowslider,kim2026flowalign,cui2026samflow}.
Although these methods support a range of edits, recoloring
may remain incomplete or introduce unwanted changes to
texture and structure.

\subsection{Generative Methods for Image Recoloring}
Training-based methods learn explicit color control from
additional data and task-specific supervision.
Paint-Anything~\cite{xie2026paintanything} uses object-level
color supervision and pure color anchors, while
ColourCrafter~\cite{yang2026colourcrafter} introduces color
reference tokens and a color loss in Lab space.
These methods require training data and additional
optimization, as well as the design of color-specific
supervision.
Training-free methods instead manipulate features during
generation.
ColorEdit~\cite{yin2025coloredit} aligns cross attention
value features with those from a reference color image,
while ColorCtrl~\cite{yin2026colorctrl} reuses source visual
attention to preserve structure and appearance.
For real images, both use inversion to obtain the source
information needed for editing, introducing an additional
computation stage.
Moreover, preserving source features can also retain the
original color, limiting the intended color change
~\cite{ouyang2025proedit}.

%% file: sec/3_analysis.tex
\section{Problem Analysis}
\label{sec:analysis}
\subsection{Preliminary Knowledge}
\label{sec:differential_editing}

\paragraph{Rectified Flow.}
Rectified Flow~\cite{liu2023rectifiedflow} learns a velocity
field connecting data and noise distributions.
Given an image latent $x_0$ and noise
$\epsilon\sim\mathcal{N}(0,I)$, the interpolation path is
\begin{equation}
    x_t=(1-t)x_0+t\epsilon,\qquad t\in[0,1],
    \label{eq:rf_interpolation}
\end{equation}
with a path velocity of $\epsilon-x_0$.
With a text condition $c$, generation follows the learned
velocity field $v_\theta(x_t,t,c)$ backward from noise at
$t=1$ to an image latent at $t=0$.

\paragraph{FlowEdit.}
As illustrated in Fig.~\ref{fig:flowedit_views}(b),
FlowEdit~\cite{kulikov_flowedit_2025} updates an editing state
using the difference between source and target velocity predictions.
We use superscripts $\textbf{\textit{src}}$, $\textbf{\textit{tar}}$, and
$\textbf{\textit{edit}}$ to distinguish source queries, target queries,
and the editing state, respectively, and subscripts to indicate time.
Let $Z_0^{\mathrm{src}}=Enc(I^{\mathrm{src}})$ be the source latent
at noise level $t=0$, with source and target descriptions
$c^{\mathrm{src}}$ and $c^{\mathrm{tar}}$.
For clarity, we describe the update over a full decreasing
schedule $1=t_0>\cdots>t_N=0$.
The editing state is initialized as
$Z_{t_0}^{\mathrm{edit}}=Z_0^{\mathrm{src}}$, and the paired
queries are constructed as
\begin{equation}
\begin{aligned}
    Z_{t_i}^{\mathrm{src}}
    &= (1-t_i)Z_0^{\mathrm{src}}+t_i\epsilon_{t_i},\\
    Z_{t_i}^{\mathrm{tar}}
    &= Z_{t_i}^{\mathrm{edit}}
       +Z_{t_i}^{\mathrm{src}}-Z_0^{\mathrm{src}}.
\end{aligned}
\label{eq:paired_queries}
\end{equation}
Here, $\epsilon_{t_i}\sim\mathcal{N}(0,I)$ is shared by
the source and target queries at each step and resampled
across steps.

Let $v_{t_i}^{\mathrm{src}}$ and $v_{t_i}^{\mathrm{tar}}$
denote the velocity predictions at time step $t_i$ for the corresponding queries
under $c^{\mathrm{src}}$ and $c^{\mathrm{tar}}$,
including inference guidance when used.
With one noise sample per step, the editing direction
and Euler update are
\begin{equation}
\begin{aligned}
    v_{t_i}^{\mathrm{edit}}
    &= v_{t_i}^{\mathrm{tar}}-v_{t_i}^{\mathrm{src}},\\
    Z_{t_{i+1}}^{\mathrm{edit}}
    &= Z_{t_i}^{\mathrm{edit}}
       +\Delta t_i\,v_{t_i}^{\mathrm{edit}},
\end{aligned}
\label{eq:differential_update}
\end{equation}
where $\Delta t_i=t_{i+1}-t_i<0$.
As shown in Fig.~\ref{fig:flowedit_views}(b), 
the red arrows along the editing path represent the increments \(\Delta t_i\,v_{t_i}^{\mathrm{edit}}\).
Multiple noise samples can instead be averaged to estimate
the expected velocity difference.
The source queries are constructed directly from
\(Z_0^{\mathrm{src}}\), so the procedure does not require
the inversion trajectory shown in Fig.~\ref{fig:flowedit_views}(a).

\subsection{Recoloring in the High-Noise Regime}
\label{sec:target_generation}
We first examine how the editing interval affects recoloring
using FlowEdit.
Figure~\ref{fig:recolor_tradeoff} compares its default
setting, which edits the final 33 steps of a 50 step schedule,
with editing over the full schedule.
In these examples, the default setting produces only partial
color changes.
Including the high-noise regime leads to stronger recoloring,
but can substantially change the object arrangement and scene
structure, causing structural deviations from the source image.
These examples highlight the potential of high-noise regime
for recoloring, as well as the challenge of preserving
source content.
RecolorFlow also uses the full schedule while better
preserving the source image.

A frequency perspective provides an intuition for this
trade-off~\cite{falck2025fourier}.
As the noise level increases, information about the source
image becomes weaker, potentially allowing larger color
changes.
Therefore, editing in the high-noise regime provides
an opportunity to modify low-frequency content such
as color.

\begin{figure}[t]
    \centering
    \includegraphics[width=\linewidth]{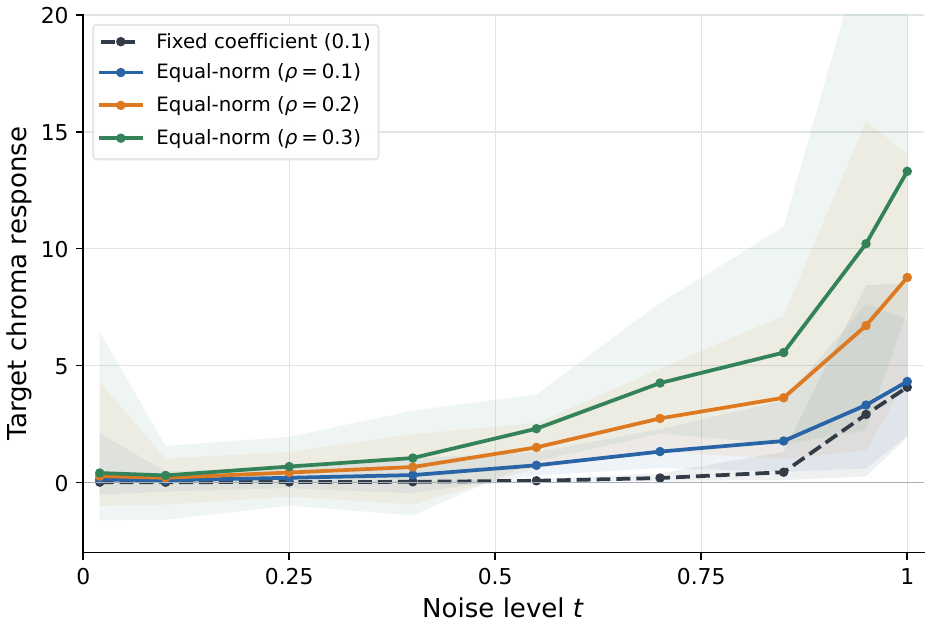}
   \caption{
    Target chroma responses across noise levels for ten
    recoloring cases.
    The fixed-coefficient curve uses a coefficient of 0.1,
    and the equal-norm curves use
    $\rho\in\{0.1,0.2,0.3\}$.
    Curves show the mean across cases, and shaded regions
    span the minimum and maximum.
}
    \label{fig:noise_color_response}
\end{figure}

We further examine how the color response varies across
noise levels.
At each noise level, we compute the difference between
the target and source velocity predictions and apply
a single update to the source latent.
We use a fixed update coefficient to compare the color responses across noise 
levels under the same update rule. We also normalize the updates to the same 
magnitude across noise levels within each case, allowing us to examine whether 
the trend persists when update magnitude is controlled. 
As shown in Fig.~\ref{fig:noise_color_response}, the
average color response increases with noise in both
settings.
Implementation and measurement details are provided in
Appendix~\ref{app:noise_color_probe}.

These results motivate using the high-noise regime for
recoloring. However, low-frequency information also contains coarse spatial structure, so such edits may also alter
the structural content, as observed with FlowEdit's full
schedule in Fig.~\ref{fig:recolor_tradeoff}.
The frequency interpretation is detailed in
Appendix~\ref{app:noise_color_probe}. 
To understand how to preserve these attributes, we next
examine how source information enters differential editing
and constrains the generation process.

\begin{figure*}[!t]
    \centering
    \includegraphics[width=\textwidth]
        {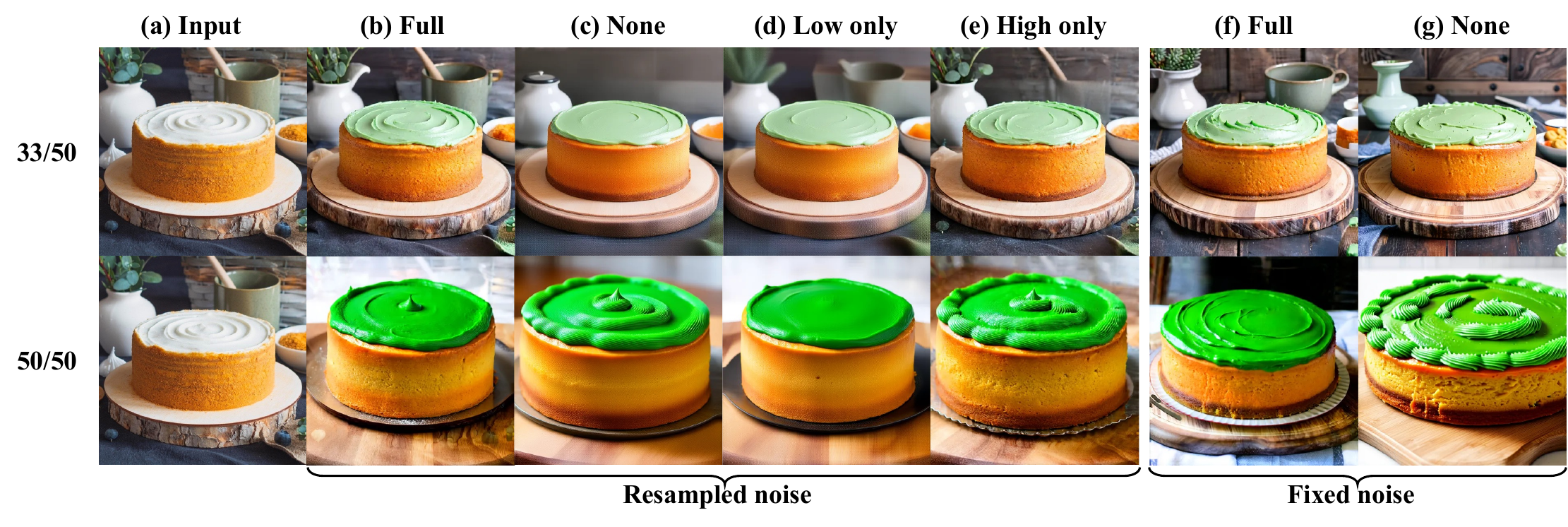}
    \caption{
    Effect of the source correction on recoloring white cake
    frosting to green.
    (a) Input image.
    (b)--(e) Results with resampled noise, using the full
    correction, no correction, only its low-frequency
    component, and only its high-frequency component,
    respectively.
    (f), (g) Results with fixed noise, using the full
    correction and no correction, respectively.
    The low- and high- frequency components are separated
    using a radial DCT cutoff of 0.25 cycles per latent pixel.
    The top and bottom rows use the final 33 steps and all
    50 steps of the same schedule, respectively.
}
    \label{fig:source_correction_noise}
\end{figure*}

\subsection{Differential Editing as Constrained Generation}
\label{sec:reinterpretation}
Using the source and target state conversion equations in
Eq.~\eqref{eq:paired_queries} and the editing state update
equation in Eq.~\eqref{eq:differential_update}, we obtain the
following equivalent formulation:
\begin{equation}
\begin{gathered}
    Z_{t_{i+1}}^{\mathrm{tar}}
    = Z_{t_i}^{\mathrm{tar}}
    +\underbrace{
        \Delta t_i v_{t_i}^{\mathrm{tar}}
    }_{\text{target generation}}\\
    +\underbrace{
        \Delta t_i
        \left(
            \epsilon_{t_i}-Z_0^{\mathrm{src}}
            -v_{t_i}^{\mathrm{src}}
        \right)
    }_{r_{t_i}}
    +\underbrace{
        t_{i+1}
        \left(
            \epsilon_{t_{i+1}}-\epsilon_{t_i}
        \right)
    }_{j_{t_i}}.
\end{gathered}
\label{eq:target_decomposition}
\end{equation}
Here, $\Delta t_i v_{t_i}^{\mathrm{tar}}$ represents
the target generation update.
The residual $r_{t_i}$ measures the discrepancy between
the reference velocity $\epsilon_{t_i}-Z_0^{\mathrm{src}}$
and the source prediction, scaled by $\Delta t_i$.
The term $j_{t_i}$ captures the displacement caused by
noise resampling.
See Appendix~\ref{app:flowedit_decomposition} for the derivation.

Equation~\eqref{eq:target_decomposition} therefore expresses
differential editing as \textbf{target generation with a
source correction, together with an additional term
caused by noise resampling.}
When editing starts at $t_0=1$, the target branch receives
pure noise $\epsilon_{t_0}$.
Source information enters the first update through
$r_{t_0}$ and is carried forward in subsequent updates.
When editing starts at $t_0<1$, the initial input to the
target branch already contains source information.

Similarly, the source state can be written as
\begin{equation}
\begin{aligned}
    Z_{t_{i+1}}^{\mathrm{src}}
    &= Z_{t_i}^{\mathrm{src}}
       +\Delta t_i v_{t_i}^{\mathrm{src}}+r_{t_i}+j_{t_i}.
\end{aligned}
\label{eq:source_query_generation}
\end{equation}
The two branches thus share the same source correction
$r_{t_i}$ and noise resampling term $j_{t_i}$.
As illustrated in Fig.~\ref{fig:flowedit_views}(c),
subtracting the source update from the target update
cancels these shared terms and recovers the differential
update in Eq.~\eqref{eq:differential_update}.
Numerical verification is provided in
Appendix~\ref{app:flowedit_decomposition}.

% This equivalence reveals a source correction already
% implicit in the original differential update.
% Yet the examples in Figure~\ref{fig:recolor_tradeoff}
% show that source preservation remains insufficient
% when high-noise regime is included.
% We next examine how this correction affects source
% preservation under different editing settings.

\subsection{Source Correction and Detail Preservation}
\label{sec:residual_role}

We next examine how source correction contributes to
detail preservation.
The source correction $r_{t_i}$ reflects the difference
between the source latent and the model's prediction of
the clean latent.
It can therefore provide source-specific information that
may not be captured by the prediction.
The derivation is provided in
Appendix~\ref{app:source_correction}.
Figure~\ref{fig:source_correction_noise} examines the
effect of source correction under different editing
intervals and noise settings.
Across the ablations, using all 50 steps produces stronger
color changes than using the final 33 steps, but also
introduces larger changes to the source structure and
appearance.

With noise resampling, removing the source correction
smooths out source details while retaining a coarse
structure, particularly with 33/50 steps
(Fig.~\ref{fig:source_correction_noise}(b), (c)).
To understand which components of $r_{t_i}$ contribute
to preservation, we separate it into low- and
high-frequency components.
Keeping only the high-frequency component restores
texture details, but some objects, such as the cup in
the upper-right corner, may disappear.
In contrast, keeping only the low-frequency component
preserves the coarse arrangement of the cake and
surrounding objects, but produces smoother textures
(Fig.~\ref{fig:source_correction_noise}(d), (e)).
% This comparison suggests that different frequency
% components of the source correction contribute to
% preserving different aspects of the source image.

With fixed noise ($j_{t_i}=0$), 
when the source correction is retained, the 33/50 result
remains close to the source and preserves plausible
texture details
(Fig.~\ref{fig:source_correction_noise}(f)).
When both $j_{t_i}$ and $r_{t_i}$ are absent, texture
details can still appear, although they differ from
those of the source
(Fig.~\ref{fig:source_correction_noise}(g)).
Together, these results suggest that source correction
helps retain source details under noise resampling, where
removing it can lead to overly smooth results.

Although the source correction contributes to
preservation, the full-schedule result with the complete
correction still differs substantially from the source
(Fig.~\ref{fig:source_correction_noise}(b)).
We therefore aim to retain the source correction and
encourage the source and target branches to predict similar
spatial changes, so that these changes can cancel when the
source velocity is subtracted from the target velocity.

%% file: sec/4_method.tex
\section{Methodology}
\label{sec:method}
The analysis in Sec.~\ref{sec:analysis} shows that source
correction helps preserve details, but does not fully
prevent structural changes in the high-noise regime.
Building on this observation, we propose \textbf{\textit{RecolorFlow}},
a training-free and inversion-free framework for real
image recoloring.

\subsection{Share to Subtract}
\label{sec:spatial_attention_sharing}
Differential editing updates the image through
$v_{t_i}^{\mathrm{tar}}-v_{t_i}^{\mathrm{src}}$. 
As shown in Eq.~\eqref{eq:source_query_generation}, the source and target state updates share $r_{t_i}$ and $j_{t_i}$, which cancel when the source update is
subtracted from the target update. 
Similarly, components shared by the source and target
velocity predictions cancel in their difference.
To reduce unintended structural changes, we share spatial attention from the source branch with the target branch. This encourages the two branches to organize image content similarly while allowing the target branch to respond to the requested color.

\paragraph{Sharing spatial attention.}
In each branch, spatial attention determines how information
from different image locations is aggregated.
Let $P^{\mathrm{src}}$ and $P^{\mathrm{tar}}$ denote the
source and target spatial attention maps, normalized over
image locations.
We blend the source map into the target map:
\begin{equation}
    \widetilde P^{\mathrm{tar}}
    = (1-\alpha)P^{\mathrm{tar}}
      + \alpha P^{\mathrm{src}},
    \label{eq:spatial_attention_sharing}
\end{equation}
where $\alpha\in[0,1]$ controls the sharing strength.
The blended map redistributes the target branch's
attention over image locations without changing its total weight.
Text attention and the target branch's value features remain
unchanged.

Sharing spatial attention encourages the two branches to 
aggregate image information in more similar way.
We denote the target velocity prediction after sharing by
$\widetilde v_{t_i}^{\mathrm{tar}}$.
The editing update then subtracts the source velocity prediction from the
modified target prediction, 
$\widetilde v_{t_i}^{\mathrm{tar}}-v_{t_i}^{\mathrm{src}}$.
This encourages similar spatial information in the two
predictions to cancel, reducing unintended structural
changes while allowing differences related to the target
color to remain.
Sharing settings are provided in Appendix~\ref{app:implementation}.

\paragraph{Sharing direction.}
Our decomposition in Eq.~\eqref{eq:target_decomposition}
shows that the source correction $r_{t_i}$ depends on the
source velocity prediction.
We therefore share spatial attention from the source branch
to the target branch.
For the same source input and conditions, this leaves the
source velocity prediction unchanged and preserves the
source correction.

In contrast, sharing attention from the target branch with
the source branch changes the source velocity prediction.
Let $\widetilde v_{t_i}^{\mathrm{src}}$ denote the modified
prediction and $\widetilde r_{t_i}$ the resulting source
correction.
For the same source input and noise sample, the change in
source correction is
\begin{equation}
    \widetilde r_{t_i}-r_{t_i}
    = -\Delta t_i
      \bigl(
          \widetilde v_{t_i}^{\mathrm{src}}
          -v_{t_i}^{\mathrm{src}}
      \bigr).
    \label{eq:sharing_direction_correction}
\end{equation}
Source-to-target sharing therefore constrains the target
prediction while preserving the source correction that
supports source detail preservation.

\begin{figure}[t]
    \centering
    \includegraphics[width=\linewidth]{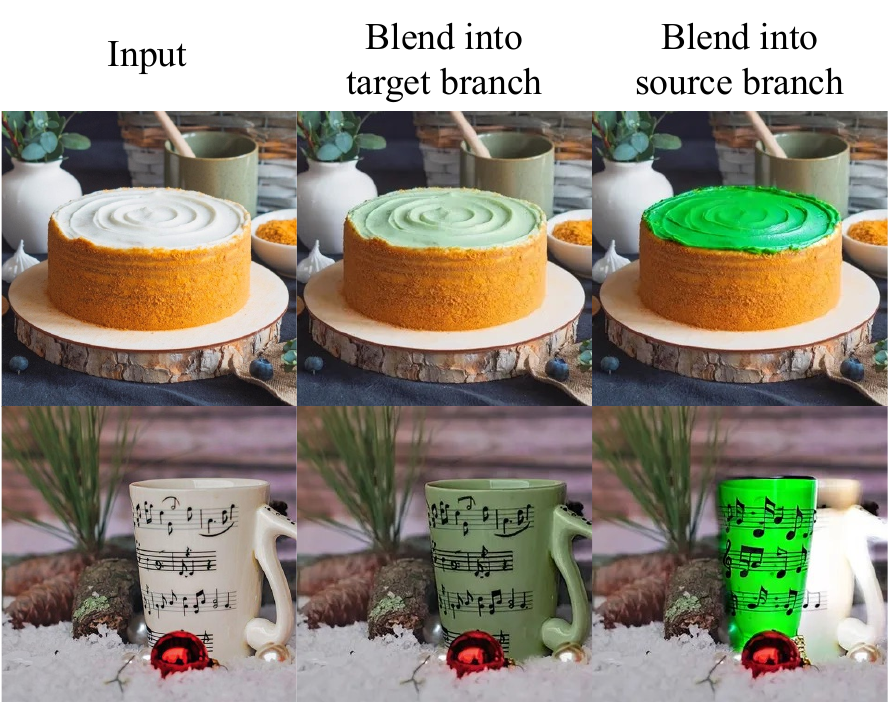}
    \caption{
        Sharing direction for recoloring cake frosting (top)
        and a printed mug (bottom) to green.
        Columns show the input, sharing source attention
        into the target branch, and sharing target attention
        into the source branch.
    }
    \label{fig:sharing_direction}
\end{figure}

Figure~\ref{fig:sharing_direction} compares the two sharing
directions.
Sharing into the target branch preserves the frosting
texture and the musical notes while recoloring both objects.
Sharing into the source branch produces a more saturated
color on the cake, but leaves a sharp boundary between
green and white regions on the mug.
This comparison shows that the sharing direction affects
both recoloring and content preservation.

\begin{figure*}[t]
    \centering
    \includegraphics[width=\textwidth]
        {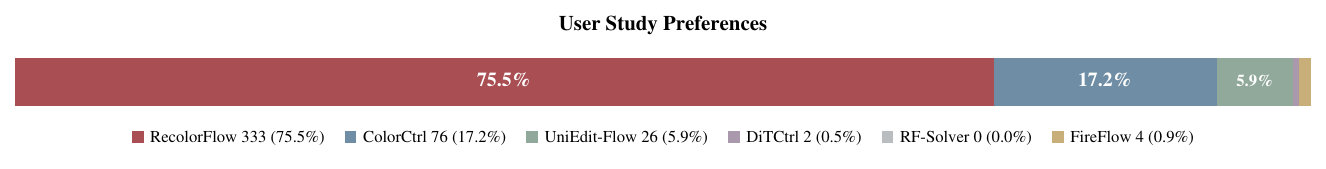}
    \caption{
        User study preferences among the 441 responses for the six methods.
    }
    \label{fig:user_study_preferences}
\end{figure*}

\begin{figure*}[t]
    \centering
    \includegraphics[width=\textwidth]{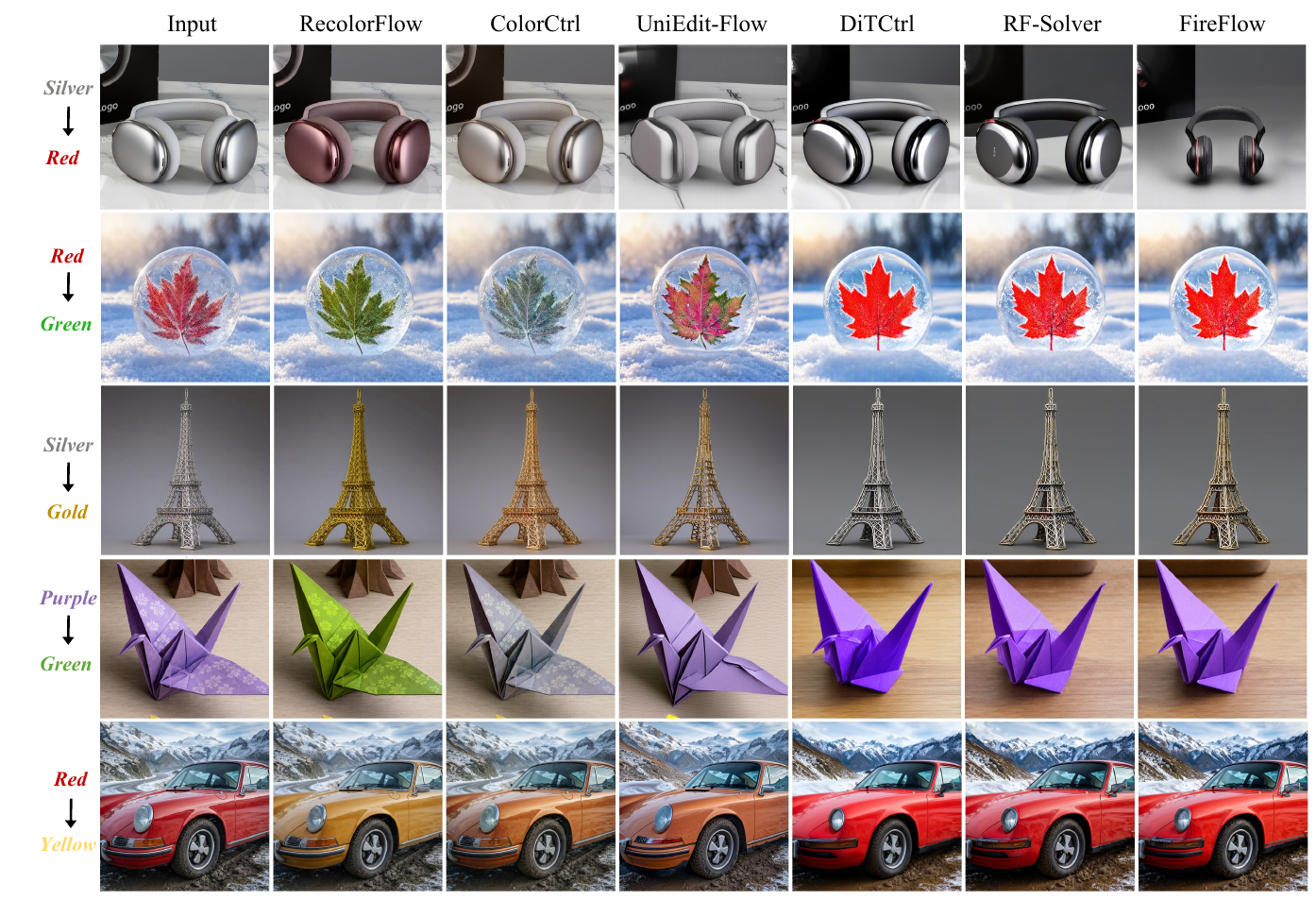}
    \caption{
        Qualitative comparison of recoloring methods on
        Recolor-Bench using SD3 Medium.
        Each row shows a source image and the results of
        the same recoloring task produced by different
        methods.
        Additional results on FLUX.1-dev are provided in
        Appendix~\ref{app:qualitative}.
    }
    \label{fig:sd3_qualitative}
\end{figure*}
\subsection{Localized Recoloring}
\label{sec:localized_recoloring}

Spatial attention sharing does not explicitly restrict
where the velocity difference acts~\cite{couairon_diffedit_2022,hu2026whereedit}.
We therefore construct an object mask $M$ from the
attention between source image and the phrase describing 
the object to be recolored.
We aggregate the attention maps and apply thresholding
and boundary smoothing to obtain a soft mask.
The mask is computed once and remains fixed throughout
editing.
Implementation details are provided in
Appendix~\ref{app:implementation}.

We initialize the editing state with the source latent,
$Z_{t_0}^{\mathrm{edit}}=Z_0^{\mathrm{src}}$, at $t_0=1$.
At each step, we construct the source and target states
using Eq.~\eqref{eq:paired_queries} and apply spatial
attention sharing.
The masked update is
\begin{equation}
\begin{aligned}
    Z_{t_{i+1}}^{\mathrm{edit}}
    &= Z_{t_i}^{\mathrm{edit}}
    + \Delta t_i\, M \odot
    \bigl(
        \widetilde v_{t_i}^{\mathrm{tar}}
        -v_{t_i}^{\mathrm{src}}
    \bigr).
\end{aligned}
\label{eq:recolorflow_update}
\end{equation}
The mask restricts the editing updates to the selected
region, while soft mask values attenuate updates near
its boundary.

%% file: sec/5_experiments.tex
\section{Experimental Validation}
\label{sec:experiments}

\begin{table}[t]
    \centering
    \caption{Composition of Recolor-Bench by image source.}
    \label{tab:benchmark_sources}
    \begin{tabular}{lrr}
        \toprule
       \textbf{Source} & \textbf{Images} & \textbf{Tasks} \\
        \midrule
        DOCCI~\cite{onoe2024docci} & 78 & 221 \\
        COCO-2017-val~\cite{lin2014coco} & 20 & 48 \\
        Qwen-Image-Bench~\cite{li2026qwenbench} & 120 & 370 \\
        Other sources    & 10  & 28  \\
        \midrule
        Total            & \textbf{228} & \textbf{667} \\
        \bottomrule
    \end{tabular}
\end{table}

\subsection{Recolor-Bench}
To evaluate both recoloring effectiveness and content
preservation, we construct \textbf{Recolor-Bench} from real photographs and
generated images, covering diverse objects and materials
across a variety of scenes and lighting conditions.
As shown in Table~\ref{tab:benchmark_sources}, the benchmark
contains 228 images and 667 recoloring tasks across
13 target color categories.
For each image, we select one or more objects or parts to
recolor and prepare source and target descriptions.
Each selected object or part can be paired with multiple
target colors, enabling the evaluation of different color
changes on the same object.
Each task also includes an object phrase identifying the
editing target.

We use SAM3~\cite{carion2026sam3} to generate candidate masks for evaluation
and manually review and correct them when needed.
These masks define the target and background regions for
evaluation and are not used as inputs to RecolorFlow.
Dataset details and examples are provided in
Appendix~\ref{app:benchmark}.

\begin{table*}[t]
    \centering
    \small
    \setlength{\tabcolsep}{3pt}
    \setlength{\fboxsep}{1.5pt}

    \definecolor{bestcolor}{RGB}{220,240,190}
    \definecolor{secondcolor}{RGB}{218,235,245}
    \definecolor{backbonecolor}{RGB}{247,242,225}
    \newcommand{\bestresult}[1]{\colorbox{bestcolor}{\textbf{#1}}}
    \newcommand{\secondresult}[1]{\colorbox{secondcolor}{#1}}

        \begin{tabular}{llc cc cc cc}
       \toprule
        \multicolumn{1}{c}{\multirow{2}{*}{\textbf{Model}}}
        & \multicolumn{1}{c}{\multirow{2}{*}{\textbf{Method}}}
        & \multicolumn{1}{c}{\textbf{Properties}}
        & \multicolumn{2}{c}{\textbf{Preservation}}
        & \multicolumn{2}{c}{\textbf{CLIP Similarity}}
        & \multicolumn{2}{c}{\textbf{Efficiency}} \\
        \cmidrule(lr){3-3}
        \cmidrule(lr){4-5}
        \cmidrule(lr){6-7}
        \cmidrule(lr){8-9}
        & & \textbf{I-free}
        & \textbf{Canny SSIM} $\uparrow$
        & \textbf{BG PSNR} $\uparrow$
        & \textbf{CLIP Edit} $\uparrow$
        & \textbf{CLIP Whole} $\uparrow$
        & \textbf{Runtime (s)} $\downarrow$
        & \textbf{VRAM (MiB)} $\downarrow$ \\
        \midrule

        \multirow{6}{*}{\textit{SD3}}
        & ColorCtrl~\cite{yin2026colorctrl}
        & \nomark
        & \bestresult{0.7584}
        & \bestresult{29.17}
        & 23.32 & 26.05 & 62.19 & 11312 \\

        & UniEdit-Flow~\cite{jiao2026unieditflow}
        & \nomark
        & 0.6128 & 24.02
        & \secondresult{23.41}
        & \secondresult{26.81}
        & 33.15 & 11240 \\

        & DiTCtrl~\cite{cai2025ditctrl}
        & \nomark
        & 0.5555 & 16.46 & 22.12 & 25.03 & \bestresult{20.34} & 12752 \\

        & RF-Solver~\cite{wang2025rfsolver}
        & \nomark
        & 0.5513 & 15.76 & 22.17 & 25.16 & 22.92 & 12752 \\

        & FireFlow~\cite{deng2025fireflow}
        & \nomark
        & 0.5522 & 15.95 & 22.55 & 25.68 & \secondresult{21.64} & 12752 \\

        & RecolorFlow 
        & \yesmark
        & \secondresult{0.7152}
        & \secondresult{29.11}
        & \bestresult{25.22}
        & \bestresult{27.57}
        & 31.95 & 12807 \\

        \midrule

        \multirow{6}{*}{\textit{FLUX}}
        & ColorCtrl~\cite{yin2026colorctrl}
        & \nomark
        & 0.6931 & 24.73
        & \secondresult{22.99}
        & \secondresult{25.52}
        & 897.28 & 880 \\

        & UniEdit-Flow~\cite{jiao2026unieditflow}
        & \nomark
        & \secondresult{0.7053}
        & \secondresult{28.65}
        & 22.67 & 25.49 & \bestresult{169.07} & 920 \\

        & DiTCtrl~\cite{cai2025ditctrl}
        & \nomark
        & 0.5860 & 16.66 & 22.02 & 25.38 & 466.98 & 918 \\

        & RF-Solver~\cite{wang2025rfsolver}
        & \nomark
        & 0.5700 & 15.20 & 21.62 & 25.03 & 592.67 & 918 \\

        & FireFlow~\cite{deng2025fireflow}
        & \nomark
        & 0.5721 & 15.47 & 21.71 & 25.20 & 425.87 & 918 \\

        & RecolorFlow 
        & \yesmark
        & \bestresult{0.7699}
        & \bestresult{30.01}
        & \bestresult{25.10}
        & \bestresult{27.30}
        & \secondresult{269.23} & 915 \\

        \bottomrule
    \end{tabular}
      \caption{
        Quantitative comparison on Recolor-Bench using
        SD3 Medium and FLUX.1-dev.
        I-free indicates that editing does not require image
        inversion.
        Preservation is evaluated with Canny SSIM and
        background PSNR, and semantic alignment with CLIP
        Edit and CLIP Whole.
        The best results are shown in \colorbox{bestcolor}{green}
        and bold, and the second-best results are shown in
        \colorbox{secondcolor}{blue}.
    }
    \label{tab:sd3_quantitative}
\end{table*}

\subsection{Experimental Setup}
\paragraph{Compared methods.}
We compare RecolorFlow with five training-free editing
methods: ColorCtrl~\cite{yin2026colorctrl},
UniEdit-Flow~\cite{jiao2026unieditflow},
DiTCtrl~\cite{cai2025ditctrl}, RF-Solver~\cite{wang2025rfsolver}, and FireFlow~\cite{deng2025fireflow}.
ColorCtrl is designed specifically for recoloring, while
the other methods provide comparisons with general editing
and attention control approaches.
We adapt DiTCtrl's attention control mechanism for image
editing and evaluate all methods on the same Recolor-Bench tasks using SD3 Medium and
FLUX.1-dev.

\paragraph{Metrics.}
We evaluate content preservation and semantic alignment.
For preservation, we use Canny SSIM to measure edge
similarity between the source and edited images, and
background PSNR to measure similarity outside the editing
region.
For semantic alignment, CLIP Edit and CLIP Whole
measure how well the edited region and the full image match the target prompt, respectively. 

\paragraph{Implementation details.}
RecolorFlow uses 50 sampling steps for SD3 and 28 for
FLUX, with editing applied over the full schedule.
For SD3, the source and target classifier-free guidance
scales are 3.5 and 13.5, respectively.
For FLUX, the corresponding built-in guidance values
are 1.5 and 3.5.
We use source-to-target attention sharing with $\alpha=0.5$
for SD3 and $\alpha=1.0$ for FLUX, together with an
automatically estimated object mask. 
We measure runtime and peak GPU memory on a single
NVIDIA RTX 3090 GPU.
Additional settings are provided in
Appendix~\ref{app:implementation}.

\subsection{Quantitative Comparison}

Table~\ref{tab:sd3_quantitative} compares the methods on
Recolor-Bench using SD3 Medium and FLUX.1-dev.
On SD3, RecolorFlow achieves the highest CLIP Edit
and CLIP Whole scores among the compared methods.
ColorCtrl obtains a higher Canny SSIM and a slightly higher
background PSNR, while RecolorFlow achieves stronger
alignment with the target descriptions.
On FLUX, RecolorFlow achieves the highest scores
across all four metrics.
Compared with the second-best results, it improves Canny
SSIM by 0.065 and background PSNR by 1.36, while increasing
CLIP Edit and CLIP Whole by 2.11 and 1.78, respectively.
These results show that RecolorFlow provides both strong
semantic alignment and content preservation on FLUX.1-dev.

For efficiency, 
RecolorFlow takes 31.95 seconds per image on SD3 and
269.23 seconds on FLUX, compared with 62.19 and 897.28
seconds for ColorCtrl, respectively.
The FLUX measurements use CPU offloading, which affects
both runtime and GPU memory usage.
Figure~\ref{fig:sd3_qualitative} compares recoloring
results on SD3 Medium across diverse objects and scenes.
The results show that RecolorFlow achieves effective
recoloring while preserving object structure, texture,
and background.
Additional qualitative results on FLUX.1-dev are
provided in Appendix~\ref{app:qualitative}.

\subsection{User Study}
\label{sec:user_study}

We conduct a user study with 21 participants to evaluate
the overall quality of recoloring results.
For each task, participants are shown the source image,
source and target prompts, the requested color change,
and results from six methods.
They select the best overall result or indicate that none
of the results is satisfactory.
The study interface is shown in
Appendix~\ref{app:user_study}.
Figure~\ref{fig:user_study_preferences} shows the
preference percentages among the 441 selections of the
six methods.
RecolorFlow receives 333 votes, corresponding to
75.5\% of these selections. 
ColorCtrl ranks second with 76 votes (17.2\%), while
each of the remaining methods receives less than 6\%.

%% file: sec/6_conclusion.tex
\section{Conclusion}

We studied real image recoloring through differential
editing.
Our analysis shows that high-noise regime enables stronger
recoloring but make content preservation more challenging.
By decomposing the differential update, we identified
the role of source correction in preserving details.
Building on these findings, we proposed RecolorFlow, a 
training-free and inversion-free framework that shares
spatial attention from the source to the target branch
while retaining the source correction.
An attention-derived mask further localizes the edit.
We also introduced Recolor-Bench for systematic evaluation
of real image recoloring.
Experiments on SD3 Medium and FLUX.1-dev, together with
a user study, demonstrate the effectiveness of RecolorFlow
in balancing recoloring and content preservation.
\section*{LLM Usage Statement}
OpenAI ChatGPT was used for language polishing to improve manuscript readability. It also assisted in developing the Recolor-Bench dataset organization website and the user study interface. The authors reviewed and revised the AI-assisted content, and take full responsibility for the accuracy and integrity of the research and final manuscript.

%% file: sec/X_suppl.tex
\clearpage
\setcounter{section}{0}
\setcounter{subsection}{0}
\renewcommand{\thesection}{\Alph{section}}
\renewcommand{\thesubsection}{\thesection.\arabic{subsection}}
\counterwithin{figure}{section}
\counterwithin{table}{section}
\counterwithin{equation}{section}
\maketitlesupplementary

% Keep appendix hyperlink destinations distinct from the main paper.
\renewcommand{\theHsection}{appendix.\Alph{section}}

% Show appendix sections and subsections in the contents.
\addtocontents{toc}{\protect\setcounter{tocdepth}{2}}

\makeatletter
\section*{Contents}
\@starttoc{toc}
\makeatother

\section{Implementation Details}
\label{app:implementation}
\subsection{Models and Inference Settings}
We use pretrained Stable Diffusion 3 Medium (SD3) and
FLUX.1-dev (FLUX) without additional training. 
Each edit takes a source image, source and target prompts,
and an object phrase for localization. 

We resize the longer image side
to 512 pixels while preserving the aspect ratio, then
adjust each side to a multiple of 16 using Lanczos
interpolation. 
The image is encoded with the corresponding VAE using
the mode of its latent distribution. Model-specific scaling
and offset are then applied before editing. The edited latent
is decoded using the same VAE. 
The backbone-specific sampling and attention sharing
settings are summarized in Table~\ref{tab:implementation_settings}.

\begin{table}[H]
\centering
\caption{
    Sampling and attention sharing settings for the two
    backbones. SD3 uses classifier-free guidance (CFG),
    whereas FLUX uses its built-in guidance.
}
\label{tab:implementation_settings}
\small
\setlength{\tabcolsep}{4pt}
\begin{tabular}{lcc}
\toprule
\textbf{Setting} & \textbf{SD3 Medium} & \textbf{FLUX.1-dev} \\
\midrule
Sampling steps           & 50 & 28 \\
Editing steps            & 50 & 28 \\
Source guidance          & 3.5 & 1.5 \\
Target guidance          & 13.5 & 3.5 \\
Sharing strength $\alpha$ & 0.5 & 1.0 \\
Sharing schedule         & Constant & Constant \\
Sharing layers           & 24 & 19 double + 38 single \\
Sharing heads            & All & All \\
\bottomrule
\end{tabular}
\end{table}

\paragraph{Sampling and numerical precision.}
Both backbones use the full editing schedule.
For each editing task, we set the random seed to 42.
At every step, we draw one Gaussian noise sample and
share it between the source and target branches.

For SD3, we use the FlowMatch Euler scheduler with a shift
of 3.
For FLUX, we use its native scheduler, which adjusts the
schedule according to the number of image tokens.
SD3 model weights use FP16, while FLUX model weights use
BF16.
The editing state and velocity difference updates use FP32
for both backbones.

\paragraph{Spatial attention sharing.}
We modify only the target branch's attention between image
locations.
For each image location, let $P^{\mathrm{src}}$ and
$P^{\mathrm{tar}}$ denote the source and target attention
distributions over image locations, as defined in
Eq.~\eqref{eq:spatial_attention_sharing}.
Let $m^{\mathrm{tar}}$ denote the total attention weight
assigned to image locations in the target branch's joint
attention.
The modified target attention weights are
\begin{equation}
    \widetilde A^{\mathrm{tar}}
    = m^{\mathrm{tar}}
    \left[
        (1-\alpha)P^{\mathrm{tar}}
        +\alpha P^{\mathrm{src}}
    \right].
\end{equation}
This preserves the target branch's total attention weight
on image locations and its attention weights on text.
The target branch retains its own value features, and
attention sharing does not modify the source branch.

For SD3, we apply sharing to all heads in its 24 layers
with $\alpha=0.5$.
For FLUX, we apply sharing to all heads in its 19
double-stream and 38 single-stream layers with
$\alpha=1.0$.
We compute the attention output correction in chunks of
image locations, without storing the full attention matrix.

\paragraph{Object localization.}
We obtain an object mask from the attention of source image
locations to the object phrase.
We add noise to the source latent at $\sigma=0.5$ and
perform four forward passes with different noise samples.
We average the attention over the object tokens, attention
heads, selected layers, and noise samples.
We then apply Otsu thresholding to the logarithm of the
averaged attention map to obtain an initial region.

For SD3, we aggregate the CLIP and T5 object tokens across
all 24 layers, using localization seeds 42, 43, 44, and 45.
For FLUX, we aggregate the T5 object tokens across the
19 double-stream layers, using four noise samples drawn
from a random sequence initialized with seed 42.

We resize the initial region to the resized image resolution.
The region is expanded by 4 pixels for SD3 and is not
expanded for FLUX.
We then soften its boundary by 4 pixels on each side.
These distances are measured at the resized image resolution.
Finally, we resize the mask to latent resolution using area
interpolation.
The mask remains fixed during editing and can be reused
for the same image and object with different target colors.

When the object phrase has no unique match in the source
prompt, we use ``a photo of \{object phrase\}'' to localize
the object and keep the original prompts for editing.

\subsection{RecolorFlow Algorithm}
\label{app:recolorflow_algorithm}
Algorithms~\ref{alg:object_localization} and
\ref{alg:recolorflow} summarize object localization and
RecolorFlow editing, respectively. 
The editing algorithm follows the target-generation
formulation in Eq.~\eqref{eq:target_decomposition}.

In Algorithm~\ref{alg:object_localization},
$F_\theta^{\mathrm{attn}}$ extracts attention from source
image locations to the object tokens and averages it over
the tokens, heads, and selected layers.

\begin{algorithm}[t]
\captionsetup{labelfont=bf,textfont=bf}
\caption{Attention-based Object Localization}
\label{alg:object_localization}
\begin{algorithmic}[1]
\Require Source latent $Z_0^{\mathrm{src}}$;
image size $(H,W)$; source prompt $c^{\mathrm{src}}$;
object phrase $o$; flow model $F_\theta$
\Ensure Soft object mask $M$

\State $c^{\mathrm{loc}} \gets c^{\mathrm{src}}$
\If{$o$ cannot be uniquely matched in $c^{\mathrm{src}}$}
    \State Set $c^{\mathrm{loc}}$ to ``a photo of $o$''
\EndIf

\For{$k=1,\ldots,4$}
    \State Sample $\epsilon^{(k)}\sim\mathcal{N}(0,I)$
    \State $Z_{\mathrm{loc}}^{(k)}
        \gets 0.5Z_0^{\mathrm{src}}
        +0.5\epsilon^{(k)}$
    \State $A^{(k)} \gets
        F_\theta^{\mathrm{attn}}
        (Z_{\mathrm{loc}}^{(k)},0.5,c^{\mathrm{loc}},o)$
\EndFor

\State $\bar A \gets
    \operatorname{Average}
    (\{A^{(k)}\}_{k=1}^{4})$
\State $M \gets
    \operatorname{Otsu}(\log\bar A)$
\State Resize $M$ to image resolution $(H,W)$
\State Expand and soften $M$
\State Resize $M$ to latent resolution using area interpolation
\State \Return $M$
\end{algorithmic}
\end{algorithm}
In Algorithm~\ref{alg:recolorflow}, $F_\theta$ denotes
the guided velocity prediction, and
$A_{t_i}^{\mathrm{src}}$ denotes the source attention used
for sharing.

\begin{algorithm}[t]
\captionsetup{labelfont=bf,textfont=bf}
\caption{RecolorFlow Editing}
\label{alg:recolorflow}
\begin{algorithmic}[1]
\Require Source image $I^{\mathrm{src}}$;
prompts $c^{\mathrm{src}}$, $c^{\mathrm{tar}}$;
object mask $M$; flow model $F_\theta$;
schedule $\{t_i\}_{i=0}^{N}$ with $t_0=1$ and $t_N=0$;
sharing strength $\alpha$
\Ensure Recolored image $I^{\mathrm{edit}}$

\State $Z_0^{\mathrm{src}}\gets
    \operatorname{Enc}(I^{\mathrm{src}})$
\State Sample $\epsilon_{t_0}\sim\mathcal{N}(0,I)$
\State $Z_{t_0}^{\mathrm{tar}}\gets
    (1-t_0)Z_0^{\mathrm{src}}
    +t_0\epsilon_{t_0}$

\For{$i=0,\ldots,N-1$}
    \State $\Delta t_i\gets t_{i+1}-t_i$
    \State $Z_{t_i}^{\mathrm{src}}\gets
        (1-t_i)Z_0^{\mathrm{src}}
        +t_i\epsilon_{t_i}$

    \State $(v_{t_i}^{\mathrm{src}},A_{t_i}^{\mathrm{src}})
        \gets F_\theta
        (Z_{t_i}^{\mathrm{src}},t_i,c^{\mathrm{src}})$
    \State $\widetilde v_{t_i}^{\mathrm{tar}}
        \gets F_\theta
        (Z_{t_i}^{\mathrm{tar}},t_i,c^{\mathrm{tar}};
        A_{t_i}^{\mathrm{src}},\alpha)$

    \State $\widetilde v_{t_i}^{\mathrm{gen}}
        \gets M\odot\widetilde v_{t_i}^{\mathrm{tar}}
        +(1-M)\odot v_{t_i}^{\mathrm{src}}$
    \State $r_{t_i}\gets\Delta t_i
        (\epsilon_{t_i}-Z_0^{\mathrm{src}}
        -v_{t_i}^{\mathrm{src}})$

    \If{$i<N-1$}
        \State Sample $\epsilon_{t_{i+1}}
            \sim\mathcal{N}(0,I)$
    \Else
        \State $\epsilon_{t_{i+1}}\gets\epsilon_{t_i}$
    \EndIf
    \State $j_{t_i}\gets t_{i+1}
        (\epsilon_{t_{i+1}}-\epsilon_{t_i})$

    \State $Z_{t_{i+1}}^{\mathrm{tar}}
        \gets Z_{t_i}^{\mathrm{tar}}
        +\Delta t_i\widetilde v_{t_i}^{\mathrm{gen}}
        +r_{t_i}+j_{t_i}$
\EndFor

\State \Return
    $\operatorname{Dec}(Z_{t_N}^{\mathrm{tar}})$
\end{algorithmic}
\end{algorithm}

\section{Noise Level and Recoloring Response}
\label{app:noise_color_probe}

\begin{figure*}[t]
    \centering
    \includegraphics[width=0.8\textwidth]{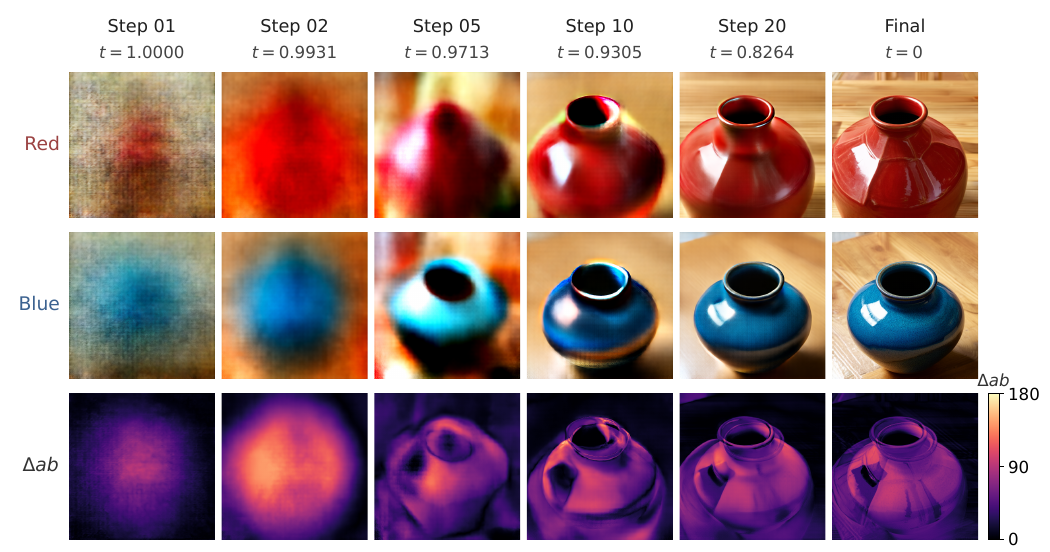}
    \caption{
        \textbf{Color-conditioned predictions during SD3 generation.}
        Two trajectories start from the same initial noise and use
        prompts that differ only in the color word.
        The first five columns show the predicted clean images
        $\hat{x}_0$ at selected steps, while the last column shows
        the final outputs.
        The bottom row visualizes the pixelwise CIELAB chromatic
        difference $\Delta ab$.
        After the first step, the trajectories evolve independently,
        so spatial and structural differences may also contribute
        to the pixelwise difference.
    }
    \label{fig:supp_sd3_vase}
\end{figure*}

\subsection{Frequency Interpretation}
We expand the frequency interpretation presented in
Sec.~\ref{sec:target_generation}.
Let $\mathcal{F}$ be a unitary Fourier transform and consider
the linear corruption
\begin{equation}
    Z_t=(1-t)Z_0+t\epsilon,
    \qquad \epsilon\sim\mathcal{N}(0,I),
\end{equation}
where $\epsilon$ is independent of $Z_0$.
For a frequency component $\omega$, define
\begin{equation}
    P(\omega)
    =
    \mathbb{E}\left[
    \left|
    (\mathcal{F}Z_0)_\omega
    -\mathbb{E}[(\mathcal{F}Z_0)_\omega]
    \right|^2
    \right].
\end{equation}
A unitary transform preserves the covariance of white noise.
The signal and noise variances at frequency $\omega$ are therefore
\begin{equation}
\begin{aligned}
    \operatorname{Var}\big[(1-t)(\mathcal{F}Z_0)_\omega\big]
    &=(1-t)^2P(\omega),\\
    \operatorname{Var}\big[t(\mathcal{F}\epsilon)_\omega\big]
    &=t^2.
\end{aligned}
\end{equation}
Their ratio gives the signal to noise ratio:
\begin{equation}
    \operatorname{SNR}_{t}(\omega)
    = \frac{(1-t)^2 P(\omega)}{t^2},
    \qquad t>0.
    \label{eq:frequency_snr}
\end{equation}
When spectral variance decreases with frequency, low-frequency
components retain a higher signal-to-noise ratio under the same
corruption level.
This is consistent with the frequency hierarchy studied for
diffusion models by Falck et al.~\cite{falck2025fourier}.
As the noise level increases, the source signal becomes weaker
relative to noise across frequencies.
This provides an intuition for why high-noise queries may allow
broader changes to the original color.

To illustrate the evolution of color and structure during
generation, Fig.~\ref{fig:supp_sd3_vase} shows predicted clean
images at selected steps of two SD3 trajectories whose prompts
differ only in the color word.
At the first step, the predictions already show different
colors, although the object remains indistinct.
Over the following steps, the vase gradually takes shape,
while its contours, reflections, and surface details become
more apparent.
The two trajectories also develop differences in shape and
appearance as they evolve independently.
% We next examine the color response to source and target prompts
% at different noise levels.

\begin{table*}[t]
    \centering
    \small
    \setlength{\tabcolsep}{6pt}
    \begin{tabular}{llll}
        \toprule
        \textbf{Object} & \textbf{Color change} & \textbf{Target sRGB}
        & \textbf{Additional source color conditions} \\
        \midrule
        Cake frosting & White $\rightarrow$ green
        & $(50,180,60)$
        & $L>55,\ \chi<30$ \\
        Furry ball & Red $\rightarrow$ light green
        & $(130,210,90)$
        & $L>20,\ a>15$ \\
        Car & Blue $\rightarrow$ red
        & $(220,40,40)$
        & $L>20,\ b<-10$ \\
        Dog fur & Yellow $\rightarrow$ blue
        & $(40,90,220)$
        & $L>20,\ a<25,\ b>10$ \\
        Printed cup & White $\rightarrow$ green
        & $(50,180,60)$
        & $L>55,\ \chi<30$ \\
        Shoes & Red $\rightarrow$ sea blue
        & $(30,140,190)$
        & $L>20,\ a>15$ \\
        Shirt & Red $\rightarrow$ green
        & $(50,180,60)$
        & $L>15,\ a>10$ \\
        Umbrella & Red $\rightarrow$ purple
        & $(145,60,180)$
        & $L>20,\ a>15$ \\
        Apples & Green $\rightarrow$ red
        & $(220,40,40)$
        & $L>20,\ a<-10$ \\
        Horse & Brown $\rightarrow$ blue
        & $(40,90,220)$
        & $L>15,\ a>5,\ b>8$ \\
        \bottomrule
    \end{tabular}
    \caption{
        Cases and fixed color evaluation regions.
        Every region additionally requires $\mathcal{M}>0.95$.
        Conditions use CIELAB values of the source image,
        with $\chi=\sqrt{a^2+b^2}$.
        Target sRGB values are diagnostic reference colors
        on the 0--255 scale, not model inputs.
    }
    \label{tab:noise_probe_cases}
\end{table*}

\subsection{Color Response Experiment}
\paragraph{Cases and experimental setup.}
We use ten recoloring cases covering different objects and
color changes, as listed in Table~\ref{tab:noise_probe_cases}.
For each case, we keep the input image, prompts, mask, and
evaluation region fixed across noise levels and update settings.
The masks are automatically generated and are not
ground-truth annotations.

We use SD3 Medium with both source and target guidance scales
set to 3.5. Attention sharing and color token reweighting are
disabled. We obtain the source latent from the mode of the VAE
posterior.

\paragraph{Velocity predictions across noise levels.}
For each case, we sample a single Gaussian noise vector
$\epsilon\sim\mathcal{N}(0,I)$ using seed 42 and reuse the
same noise across nine noise levels
\(\mathcal{T}=\{0.02,\,0.10,\,0.25,\,0.40,\,0.55,\,0.70,\,0.85,\allowbreak\,0.95,\,1.00\}\).
At each noise level, we construct a shared input for both
branches by adding noise to the source latent.
\begin{equation}
    Z_t^{\mathrm{src}}
    = Z_t^{\mathrm{tar}}
    = (1-t)Z_0^{\mathrm{src}}+t\epsilon.
\end{equation}
Using the source and target prompts, respectively, the two
branches predict velocities whose difference is given by
\begin{equation}
    \delta v_t
    = v_t^{\mathrm{tar}}-v_t^{\mathrm{src}}.
\end{equation}
Because the two branches share the same input, unconditional
conditioning, and guidance scale, their unconditional
contributions cancel in the difference.
Each noise level is queried independently.
Unlike a complete FlowEdit trajectory, the probe neither
accumulates editing offsets nor resamples noise between queries.

\begin{figure}[t]
    \centering
    \includegraphics[width=\linewidth]{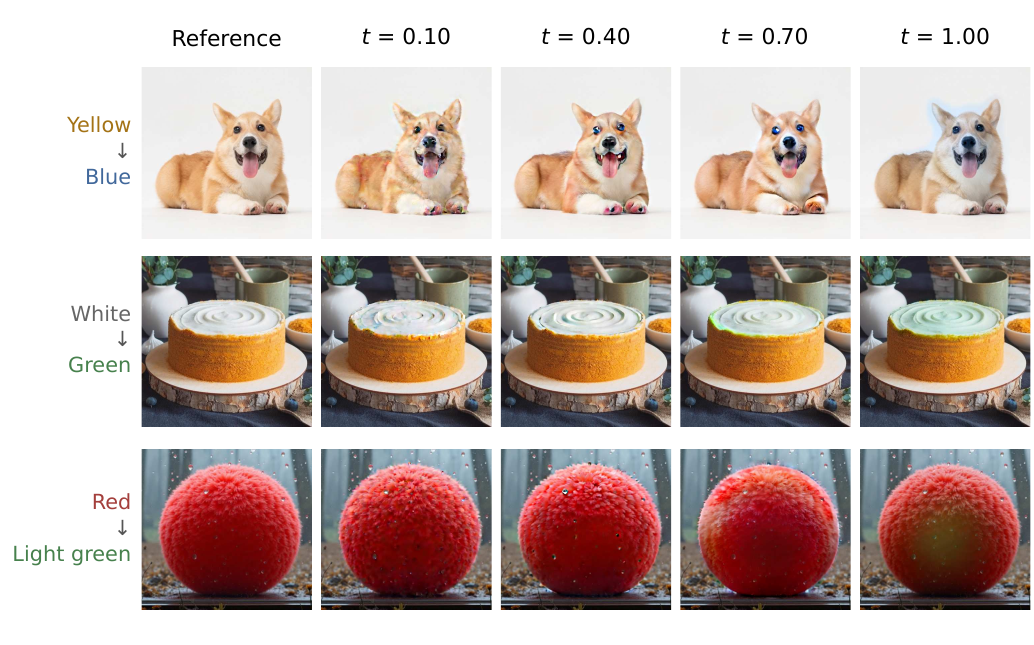}
    \caption{
        \textbf{Examples of single-update color responses.}
        Reference images and probe outputs are shown for three cases
        at four noise levels.
        Each probe output is obtained by applying an independently
        computed update with normalized dose $\rho=0.3$ to the source
        latent and decoding it without subsequent denoising.
    }
    \label{fig:supp_noise_probe_examples}
\end{figure}

\paragraph{Update magnitude control.}
Let $\mathcal{M}$ denote the soft mask at image resolution, and
let $M$ be its latent-resolution counterpart obtained by area
interpolation. For a prediction difference with $C$ channels,
we define the mask-weighted root mean square as
\begin{equation}
    R_M(\delta v_t)
    =
    \left(
    \frac{
    \sum_{c,p} M_p^2(\delta v_{t,c,p})^2
    }{
    C\sum_p M_p^2
    }
    \right)^{1/2},
\end{equation}
where $p$ indexes latent spatial positions and the squared mask
values serve as weights.
We compare a fixed-coefficient update with normalized updates.
\begin{equation}
\begin{aligned}
    \Delta Z_t^{\mathrm{raw}}
    &=-\alpha M\odot\delta v_t,\\
    \Delta Z_t^{(\rho)}
    &=-\rho
    \frac{M\odot\delta v_t}{R_M(\delta v_t)}.
\end{aligned}
\label{eq:app_probe_updates}
\end{equation}
We use $\alpha=0.1$ and
$\rho\in\{0.1,0.2,0.3\}$.
The negative signs follow the decreasing time convention
in Eq.~\eqref{eq:differential_update}.
For numerical stability, $R_M(\delta v_t)$ is clamped below
at $10^{-12}$.

When this floor is inactive,
\begin{equation}
    \left\|\Delta Z_t^{(\rho)}\right\|_2^2
    =\rho^2 C\sum_p M_p^2.
\end{equation}
Thus, for a fixed mask and dose, the latent update norm is the
same across noise levels within each case. It can differ across
cases because their masks differ.

For either update mode, the probe image is
\begin{equation}
    I_t^{\mathrm{probe}}
    =Dec\left(Z_0^{\mathrm{src}}+\Delta Z_t\right).
\end{equation}
No subsequent denoising is performed.
The experiment comprises 90 paired queries across ten cases
and nine noise levels, yielding 360 probe conditions under
the four update settings.

Figure~\ref{fig:supp_noise_probe_examples} shows examples at
four noise levels with $\rho=0.3$.
At higher noise levels, the cake frosting develops a green tint,
the ball shows a weaker red color in its center, and the dog's
head becomes bluish.
Some updates also alter local appearance, particularly around
the dog's eyes and face.
These images visualize the effect of a single update.

\subsection{Target Chroma Response}
To quantify the color response to the single updates described
above, we measure how the probe images change relative to the
VAE reconstruction of the source image.
We define this reference image as
\begin{equation}
    I^{\mathrm{ref}}=Dec(Z_0^{\mathrm{src}}).
\end{equation}

Decoded images are mapped to $[0,1]$ and clipped before
evaluation.
CIELAB values are computed from the floating point images
using \texttt{skimage.color.rgb2lab}, before PNG quantization.

\paragraph{Fixed evaluation regions.}
The evaluation region $\Omega$ is distinct from the soft mask
used to gate updates.
It contains source pixels satisfying $\mathcal{M}>0.95$
and the source color conditions in
Table~\ref{tab:noise_probe_cases}.
These conditions select pixels with the relevant source color
while reducing contributions from other colors inside the object
mask, such as printed patterns.
The region is fixed for all probe outputs and is not recomputed
from edited images.

\begin{figure}[t]
    \centering
    \includegraphics[width=\linewidth]{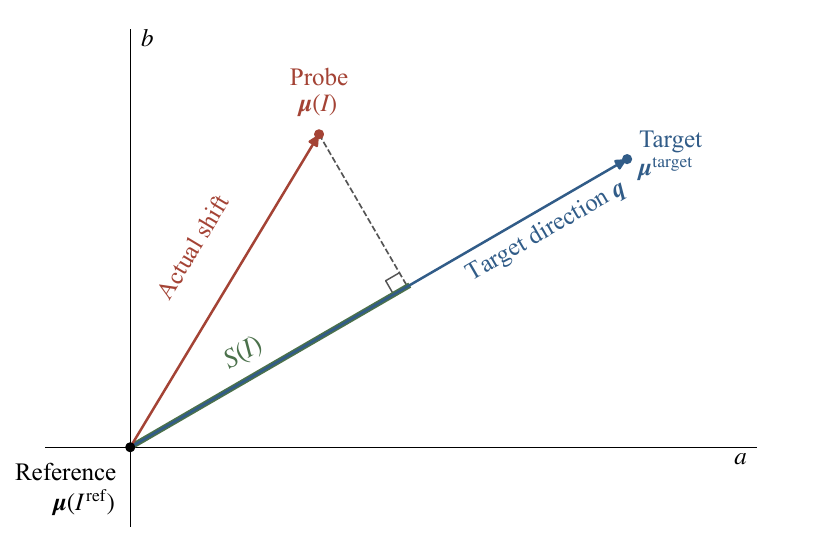}
    \caption{
        \textbf{Illustration of the target chroma response.}
        The score $S(I)$ is the projection of the actual chroma shift
        onto the direction from the reference chroma to the target
        chroma. The positions are schematic.
    }
    \label{fig:supp_chroma_response}
\end{figure}

\paragraph{Directional color score.}
Let $\boldsymbol{\mu}(I)$ be the mean CIELAB chroma in $\Omega$,
\begin{equation}
    \boldsymbol{\mu}(I)
    =
    \frac{1}{|\Omega|}
    \sum_{p\in\Omega}
    \begin{bmatrix}
        a(I_p)\\
        b(I_p)
    \end{bmatrix}.
\end{equation}
We convert the target sRGB reference in
Table~\ref{tab:noise_probe_cases} to a chroma vector
$\boldsymbol{\mu}^{\mathrm{target}}$ and define
\begin{equation}
    \boldsymbol{q}
    =
    \frac{
    \boldsymbol{\mu}^{\mathrm{target}}
    -\boldsymbol{\mu}(I^{\mathrm{ref}})
    }{
    \left\|
    \boldsymbol{\mu}^{\mathrm{target}}
    -\boldsymbol{\mu}(I^{\mathrm{ref}})
    \right\|_2
    }.
\end{equation}
The target chroma response projects the color change relative
to the reference image onto the target direction
(Fig.~\ref{fig:supp_chroma_response}) and is given by
\begin{equation}
    S(I)
    =
    \boldsymbol{q}^{\top}
    \left[
    \boldsymbol{\mu}(I)
    -\boldsymbol{\mu}(I^{\mathrm{ref}})
    \right].
    \label{eq:app_chroma_response}
\end{equation}
A positive value indicates a color shift with a component in
the target direction, while a negative value indicates a shift
in the opposite direction.
The reference colors define a diagnostic direction;
they are not exact color ground truth or conditioning signals.

This score measures the directional color response to an
individual update.
For example, partial removal of the source color can increase
the score as the color moves in the target direction.

\subsection{Aggregation and Additional Results}

For each noise level, Fig.~\ref{fig:noise_color_response}
plots the mean target chroma response $S$ across the ten cases
for the fixed-coefficient update and the three normalized doses.
The shaded regions span the minimum and maximum across
cases.
All observations, including negative responses, are retained.
Lines connect the measured points without smoothing.

To examine whether the aggregate trend is driven by a few
cases, we also compare responses within each case.
For each case, we average the responses at the four noise
levels with $t\leq0.4$ and compare them with the average at
$t=0.85$ and $t=0.95$.
The latter excludes the pure noise query at $t=1$.
For each of the three normalized doses, all ten cases have a
higher average response in the higher-noise interval.
Table~\ref{tab:noise_probe_intervals} reports the corresponding
averages across cases.

\begin{table}[t]
    \centering
    \small
    \begin{tabular}{lrr}
        \toprule
        \textbf{Update mode} & \textbf{Lower noise} & \textbf{Higher noise} \\
        \midrule
        Unnormalized & 0.013 & 1.670 \\
        $\rho=0.1$ & 0.180 & 2.538 \\
        $\rho=0.2$ & 0.384 & 5.163 \\
        $\rho=0.3$ & 0.603 & 7.883 \\
        \bottomrule
    \end{tabular}
    \caption{
        Mean target chroma response over ten cases.
        Lower noise averages $t\in\{0.02,0.10,0.25,0.40\}$;
        higher noise averages $t\in\{0.85,0.95\}$.
    }
    \label{tab:noise_probe_intervals}
\end{table}

Individual responses need not increase monotonically with noise.
For example, at $\rho=0.3$, the ball response decreases from
5.48 at $t=0.85$ to 2.23 at $t=0.95$, before increasing to
12.91 at $t=1$.
Overall, these cases show stronger color responses at higher
noise levels.

The normalized updates control the latent update magnitude
across noise levels within each case.
All queries are performed independently, without accumulating
trajectory changes.
The experiment covers ten cases on SD3, using fixed masks and
one noise seed per case.

\section{Derivation of Source-Constrained Generation}
\label{app:flowedit_decomposition}

\begin{figure*}[t]
    \centering
    \includegraphics[width=\textwidth]{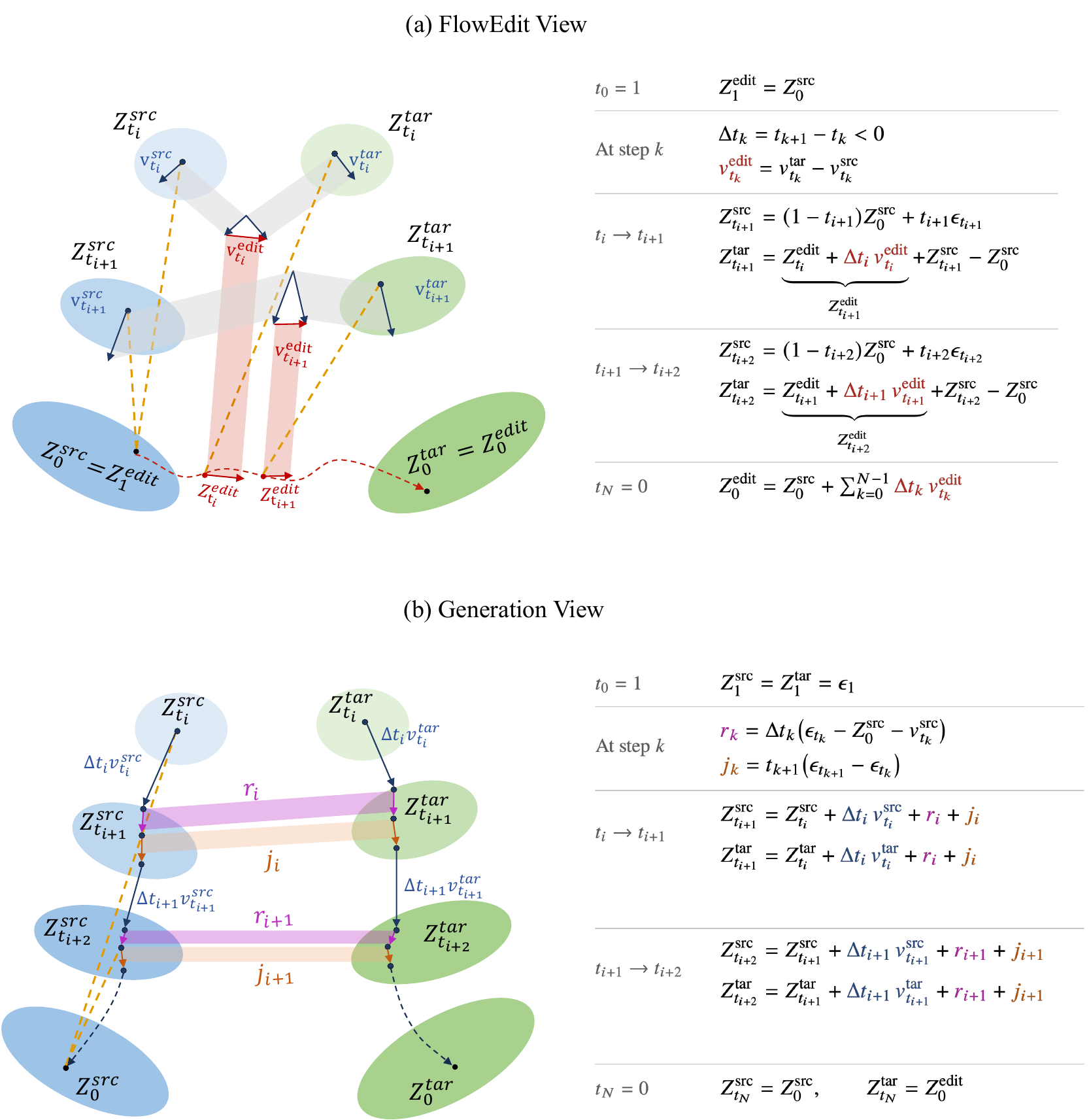}
    \caption{
        \textbf{Two views of the same FlowEdit trajectory.}
        (a) FlowEdit updates the editing state using the
        difference between target and source velocities.
        (b) The generation view expresses the same process
        as coupled source and target query updates, with
        shared source correction $r$ and noise displacement $j$.
        The equations illustrate two consecutive updates.
    }
    \label{fig:two_step_views}
\end{figure*}

This section derives the source-constrained generation
formulation from the FlowEdit differential update.
We establish its equivalence to the original update and
numerically compare the two formulations on two editing tasks.
Figure~\ref{fig:two_step_views} traces two consecutive FlowEdit
updates in both the editing and generation views.

\subsection{Derivation of the Equivalent Recursions}
\paragraph{Proposition.}
Consider a decreasing schedule $1\geq t_0>\cdots>t_N=0$,
the paired queries in Eq.~\eqref{eq:paired_queries}, and the
FlowEdit update in Eq.~\eqref{eq:differential_update}.
In exact arithmetic, these relations are equivalent to the
coupled recursions in Eqs.~\eqref{eq:target_decomposition}
and~\eqref{eq:source_query_generation}, provided that the
initial states satisfy the paired-query relations and both
formulations use the same noise samples and velocity predictions
at corresponding queries.

\paragraph{Proof.}
Let $\Delta t_i=t_{i+1}-t_i<0$ for $i=0,\ldots,N-1$.
For $i=0,\ldots,N$, the paired queries can be written as
\begin{equation}
\begin{aligned}
    Z_{t_i}^{\mathrm{src}}
    &= (1-t_i)Z_0^{\mathrm{src}}
       +t_i\epsilon_{t_i},\\
    Z_{t_i}^{\mathrm{tar}}
    &= Z_{t_i}^{\mathrm{edit}}
       +t_i\left(
       \epsilon_{t_i}-Z_0^{\mathrm{src}}
       \right).
\end{aligned}
\label{eq:app_query_coordinates}
\end{equation}
The value assigned to $\epsilon_{t_N}$ is arbitrary because
$t_N=0$; it does not affect either query or the final update.
The second relation expresses the target query as
the editing state plus a coordinate offset determined
by the source image, noise level, and noise sample.

\paragraph{A step with the current noise sample.}
FlowEdit updates the editing state according to
\begin{equation}
    Z_{t_{i+1}}^{\mathrm{edit}}
    =
    Z_{t_i}^{\mathrm{edit}}
    +\Delta t_i
    \left(
    v_{t_i}^{\mathrm{tar}}
    -v_{t_i}^{\mathrm{src}}
    \right).
\end{equation}
To express the updated state in target-query coordinates,
we first retain the current noise sample $\epsilon_{t_i}$
and define an intermediate query
\begin{equation}
    \widetilde Z_{t_{i+1}}^{\mathrm{tar}}
    :=
    Z_{t_{i+1}}^{\mathrm{edit}}
    +t_{i+1}
    \left(
    \epsilon_{t_i}-Z_0^{\mathrm{src}}
    \right).
    \label{eq:app_fixed_noise_query}
\end{equation}
Let $\bar v_{t_i}^{\mathrm{src}}
:=\epsilon_{t_i}-Z_0^{\mathrm{src}}$.
Substituting the differential update and
$t_{i+1}=t_i+\Delta t_i$ gives
\begin{equation}
\begin{aligned}
    \widetilde Z_{t_{i+1}}^{\mathrm{tar}}
    &= Z_{t_i}^{\mathrm{tar}}
       +\Delta t_i
       \left(
       v_{t_i}^{\mathrm{tar}}
       -v_{t_i}^{\mathrm{src}}
       +\bar v_{t_i}^{\mathrm{src}}
       \right)\\
    &= Z_{t_i}^{\mathrm{tar}}
       +\Delta t_i v_{t_i}^{\mathrm{tar}}
       +r_{t_i},
\end{aligned}
\end{equation}
where
\begin{equation}
\begin{aligned}
    r_{t_i}
    &= \Delta t_i
       \left(
       \bar v_{t_i}^{\mathrm{src}}
       -v_{t_i}^{\mathrm{src}}
       \right)\\
    &= (t_i-t_{i+1})
       \left(
       v_{t_i}^{\mathrm{src}}
       -\bar v_{t_i}^{\mathrm{src}}
       \right).
\end{aligned}
\end{equation}
Thus, when the noise sample is held fixed, the intermediate
target query is obtained by applying the target velocity update
and the source correction $r_{t_i}$.

\paragraph{Transition to the next noise sample.}
The target query at the next time uses the corresponding noise
sample $\epsilon_{t_{i+1}}$ and satisfies
\begin{equation}
    Z_{t_{i+1}}^{\mathrm{tar}}
    =
    Z_{t_{i+1}}^{\mathrm{edit}}
    +t_{i+1}
    \left(
    \epsilon_{t_{i+1}}-Z_0^{\mathrm{src}}
    \right).
\end{equation}
Subtracting Eq.~\eqref{eq:app_fixed_noise_query}
therefore yields
\begin{equation}
\begin{aligned}
    Z_{t_{i+1}}^{\mathrm{tar}}
    -\widetilde Z_{t_{i+1}}^{\mathrm{tar}}
    &=
    t_{i+1}
    \left(
    \epsilon_{t_{i+1}}-\epsilon_{t_i}
    \right)\\
    &=j_{t_i}.
\end{aligned}
\end{equation}
Adding this coordinate displacement recovers
\begin{equation}
    Z_{t_{i+1}}^{\mathrm{tar}}
    =
    Z_{t_i}^{\mathrm{tar}}
    +\Delta t_i v_{t_i}^{\mathrm{tar}}
    +r_{t_i}+j_{t_i}.
\end{equation}
\paragraph{Shared residual and equivalence.}
Using the source-query definition and the expressions
for $r_{t_i}$ and $j_{t_i}$, we obtain
\begin{equation}
\begin{aligned}
    &Z_{t_{i+1}}^{\mathrm{src}}
     -Z_{t_i}^{\mathrm{src}}\\
    &\quad=
    \Delta t_i
    \left(
        \epsilon_{t_i}-Z_0^{\mathrm{src}}
    \right)+j_{t_i}\\
    &\quad=
    \Delta t_i v_{t_i}^{\mathrm{src}}
    +r_{t_i}+j_{t_i}.
\end{aligned}
\end{equation}
Thus, both recursions contain the same correction and noise
coordinate displacement.
Conversely, suppose that the paired-query relation holds at
step $i$ and that both coupled recursions are applied using the
same $r_{t_i}$ and $j_{t_i}$.
Reconstructing the editing state from their difference gives
\begin{equation}
\begin{aligned}
    Z_{t_{i+1}}^{\mathrm{edit}}
    &=Z_0^{\mathrm{src}}
      +Z_{t_{i+1}}^{\mathrm{tar}}
      -Z_{t_{i+1}}^{\mathrm{src}}\\
    &=Z_{t_i}^{\mathrm{edit}}
      +\Delta t_i
      \left(
          v_{t_i}^{\mathrm{tar}}
          -v_{t_i}^{\mathrm{src}}
      \right).
\end{aligned}
\end{equation}
The shared terms cancel, recovering the original FlowEdit update.
Moreover, the source recursion preserves the first relation in
Eq.~\eqref{eq:app_query_coordinates}, while the reconstruction
preserves the second.
Since both relations hold at initialization, induction gives
the equivalence at every step.

\paragraph{Initialization and endpoints.}
For an editing interval starting at $t_0\in(0,1]$,
the initialization
$Z_{t_0}^{\mathrm{edit}}=Z_0^{\mathrm{src}}$
and the paired-query relation imply
\begin{equation}
\begin{aligned}
    Z_{t_0}^{\mathrm{tar}}
    &=(1-t_0)Z_0^{\mathrm{src}}
      +t_0\epsilon_{t_0},\\
    Z_{t_N}^{\mathrm{tar}}
    &=Z_{t_N}^{\mathrm{edit}},
    \qquad t_N=0.
\end{aligned}
\label{eq:target_generation_endpoints}
\end{equation}
For the full interval, $t_0=1$, the target query starts
from pure noise.
For a truncated interval, it starts from a noisy
interpolation of the source image.
At $t_N=0$, the coordinate offset vanishes, so the target
query and the editing state are the same final latent. \hfill$\square$

\subsection{Numerical Verification}
We numerically compare the two formulations on a shape-editing
task and a recoloring task, both using the same source image of
a round cake with white frosting.
The target prompts specify a square cake and green frosting,
respectively.
We use SD3 Medium at $512\times512$ resolution with a 50-step
schedule, editing over the final 33 steps.
The source and target guidance scales are 3.5 and 13.5,
respectively, and the random seed is 42.
At each step, the source and target queries share one newly
sampled noise tensor.
Attention sharing and spatial masking are disabled.

For each task, we compute the editing state with the original
differential update and the target state with
Eq.~\eqref{eq:target_decomposition}.
The two recursions use the same noise samples and guided
velocity predictions at each step.
Model inference uses FP16, guided velocities are computed in
FP32, and states are accumulated in FP64 to compare the two
recursions at high numerical precision.

At each editing step, we compare the target state with the
editing state expressed in target-query coordinates.
We measure their maximum absolute discrepancy over the
editing trajectory as
\begin{equation}
    E_{\max}
    =
    \max_i
    \left\|
    Z_{t_i}^{\mathrm{tar}}
    -
    \left(
    Z_{t_i}^{\mathrm{edit}}
    +Z_{t_i}^{\mathrm{src}}
    -Z_0^{\mathrm{src}}
    \right)
    \right\|_{\infty}.
\end{equation}
The maximum discrepancies are $1.33\times10^{-15}$ for the
shape-editing task and $1.78\times10^{-15}$ for the recoloring
task. The final decoded images are identical.
\textit{These results show that the two recursions agree to
numerical precision under shared model evaluations.}

% Previous version of Appendix D (preserved).

\begingroup
\makeatletter
\advance\c@section\@ne
\makeatother
\setcounter{figure}{0}
\begin{figure*}[t]
    \centering
    \includegraphics[width=0.84\textwidth]{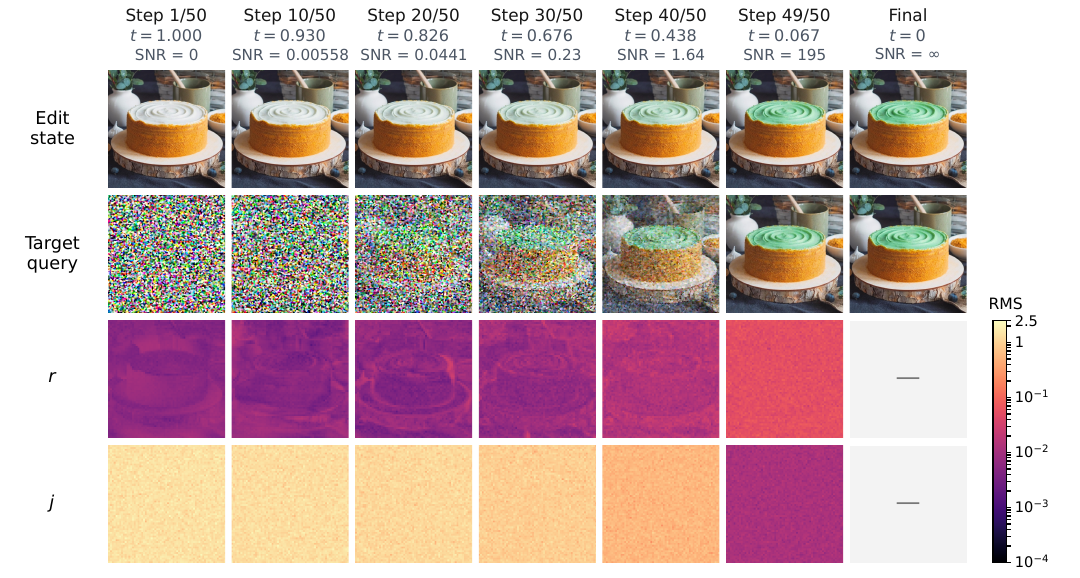}\\[2pt]
    \includegraphics[width=0.68\textwidth]{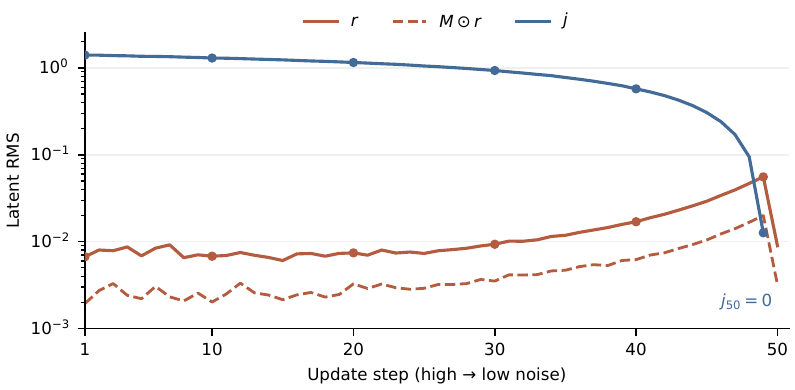}
    \caption{
        \textbf{Editing trajectory and shared terms in RecolorFlow.}
        Editing states, target queries, and spatial RMS maps of
        $r$ and $j$ are shown at selected steps, followed by
        full-latent RMS curves.
    }
    \label{fig:supp_source_correction_trajectory}
\end{figure*}
\endgroup

\section{Analysis of the Source Correction}
\label{app:source_correction}
% The early float above is the first figure of Section D.
\setcounter{figure}{1}

\subsection{Source Correction and Noise Resampling}
As shown in Sec.~\ref{sec:reinterpretation}, the source and
target recursions share two terms, $r_{t_i}$ and $j_{t_i}$.
The source correction $r_{t_i}$ depends on the difference
between the reference velocity and the source velocity
prediction.
The term $j_{t_i}$ accounts for the change in query
coordinates caused by noise resampling between consecutive
steps.

For the masked RecolorFlow update in
Eq.~\eqref{eq:recolorflow_update}, the target query satisfies
\begin{equation}
\begin{aligned}
    Z_{t_{i+1}}^{\mathrm{tar}}
    ={}& Z_{t_i}^{\mathrm{tar}} + r_{t_i} + j_{t_i}\\
    &+ \Delta t_i \left[
        M\odot\widetilde v_{t_i}^{\mathrm{tar}}
        +(1-M)\odot v_{t_i}^{\mathrm{src}}
      \right].
\end{aligned}
\label{eq:masked_target_decomposition}
\end{equation}
The mask blends the target and source velocity predictions,
where $\widetilde v_{t_i}^{\mathrm{tar}}$ includes attention
sharing.

The target query is constructed by adding a noise-dependent
offset to the editing state.
At the next step, a new noise sample gives a different offset
and therefore a different query, even for the same editing
state.
The term $j_{t_i}$ is the displacement between these two
noise-dependent query coordinates.

In Fig.~\ref{fig:supp_source_correction_trajectory}, the frosting
gradually turns green in the editing states shown in the first row.
In the second row, the cake becomes recognizable in the noisy
target queries as $t$ decreases.
The spatial RMS maps of $r$ trace the outlines of the cake and
nearby objects, while those of $j$ show a noise-like pattern.
Since $j_{t_i}$ is the difference of two independent standard
Gaussian samples scaled by $t_{i+1}$, its standard deviation
per latent component is $\sqrt{2}\,t_{i+1}$ and falls to zero
at the final update.

% Figure~\ref{fig:supp_source_correction_trajectory} shows
% the editing trajectory and the corresponding $r$ and $j$.
% The spatial distribution of $r$ reveals contours of the cake
% and surrounding scene, while $j$ exhibits a noise-like pattern.

% The decoded editing states gradually change the frosting color.
% In the second row, the noisy target queries become clearer
% at lower noise levels.
% The spatial RMS map of $r$ shows contours related to the cake
% and surrounding scene, whereas the map of $j$ has a noise-like
% pattern.

% For independent standard Gaussian noise samples, their
% difference is also Gaussian.
% Consequently, $j_{t_i}$ is a Gaussian displacement scaled by
% $t_{i+1}$.
% Its scale decreases as the trajectory approaches $t=0$,
% where the noise-dependent offset vanishes.

To interpret the source correction, define the clean source
estimate for $t_i>0$ as
\begin{equation}
    \widehat{Z}_{0\mid t_i}^{\mathrm{src}}
    = Z_{t_i}^{\mathrm{src}}
      -t_i v_{t_i}^{\mathrm{src}}.
\end{equation}
Substituting the source query in
Eq.~\eqref{eq:paired_queries} into the definition of
$r_{t_i}$ gives
\begin{equation}
    r_{t_i}
    =-\frac{\Delta t_i}{t_i}
    \left(
        Z_0^{\mathrm{src}}
        -\widehat{Z}_{0\mid t_i}^{\mathrm{src}}
    \right).
    \label{eq:source_correction}
\end{equation}
Thus, the source correction is proportional to the difference
between the source latent and its clean estimate.
The relation also holds for the guided source prediction used
in our method.

The rectified flow objective provides an interpretation of
this difference.
Under the squared-error objective, the optimal unconstrained
conditional velocity predictor is
\begin{equation}
    v^*(u,t,c)
    =\mathbb{E}[\epsilon-x_0\mid x_t=u,t,c].
    \label{eq:rf_conditional_mean}
\end{equation}
Its associated clean estimate is the conditional mean of
$x_0$ given the query and condition.
When the noisy query is compatible with multiple images,
this estimate averages over them and can smooth ambiguous
details, particularly high-frequency components with low
signal-to-noise ratios~\cite{falck2025fourier}.
The difference between the specific source latent and its
clean estimate can therefore contain source-specific
information, consistent with the structure visible in the
spatial RMS maps of $r$.

Under noise resampling, the model evaluates the editing
trajectory through a sequence of differently perturbed queries.
This process reduces reliance on a single noise realization,
but details that are not consistently recovered by the
predictions can become less pronounced.
The source correction introduces information from the
specific source latent at each step.
Its role is illustrated in
Fig.~\ref{fig:source_correction_noise}, where removing the
correction under noise resampling produces smoother results.

\subsection{Frequency Composition of the Source Correction}
\begin{figure}[t]
    \centering
    \includegraphics[width=\linewidth]
        {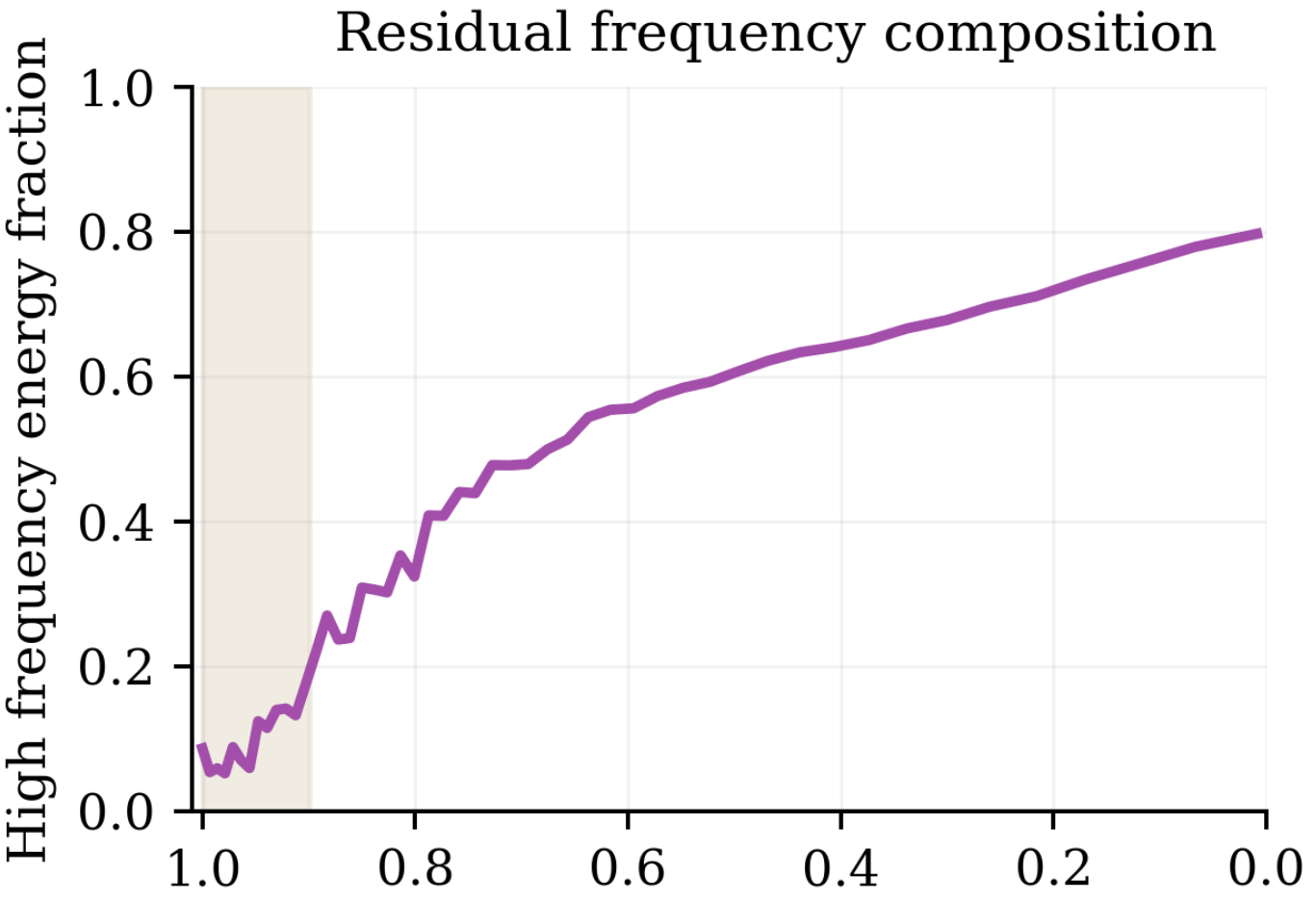}
    \caption{
        Frequency composition of the source correction along
        a 50-step RecolorFlow trajectory recoloring white cake
        frosting to green.
        The curve shows the fraction of correction DCT energy
        above 0.25 cycles per latent pixel.
        Shading indicates $t_i\geq0.9$.
    }
    \label{fig:residual_frequency}
\end{figure}

Figure~\ref{fig:residual_frequency} shows the fraction of the
DCT energy of $r_{t_i}$ above 0.25 cycles per latent pixel
along the cake recoloring trajectory.
This fraction stays below 0.2 for $t_i\geq0.9$ and rises to
about 0.8 near the final update.
By Eq.~\eqref{eq:source_correction}, $r_{t_i}$ is proportional
to the difference between the source latent and the model's
clean estimate of it, so the same energy fractions apply to
that difference.
Early in denoising, the estimate differs from the source mainly
at coarse spatial scales. By the final steps, fine-scale
differences account for most of the remaining discrepancy,
with about one fifth of its energy still at lower frequencies.

\subsection{Interventions under Different Noise Settings}
To examine the effect of the source correction, we compare
interventions under noise resampling and fixed noise.
The results are shown in
Fig.~\ref{fig:source_correction_noise}.
We use SD3 Medium to recolor white cake frosting to green,
editing over either the final 33 steps or all 50 steps of the
same schedule.

At each editing step, we replace the source correction
$r_{t_i}$ in Eq.~\eqref{eq:target_decomposition} with an
intervention $R_{t_i}$.
Under noise resampling, we compare the full correction, zero,
its low-frequency component $L(r_{t_i})$, and its
high-frequency component $H(r_{t_i})$.
We compute $L$ using an orthonormal two-dimensional DCT on
each latent channel, retaining coefficients with radial
frequency at or below 0.25 cycles per latent pixel.
The complementary component is
$H(r_{t_i})=r_{t_i}-L(r_{t_i})$.

Under fixed noise, the same noise sample is used at every
step, giving $j_{t_i}=0$.
In this setting, we compare the full correction with zero.

With noise resampling and the final 33 steps, the full
correction retains the cake's surface texture, the frosting
pattern, and details of the surrounding scene
(Fig.~\ref{fig:source_correction_noise}(b)).
Removing the correction produces a smoother cake and
frosting, with simplified details in the background
(Fig.~\ref{fig:source_correction_noise}(c)).
The comparison illustrates how the correction contributes to
preserving details of the source in this setting.

The frequency interventions further distinguish the effects
of its components.
With only the low-frequency component, the coarse arrangement
of the cake and surrounding objects remains, while the cake
surface and frosting become smoother
(Fig.~\ref{fig:source_correction_noise}(d)).
With only the high-frequency component, fine texture and the
frosting pattern are more apparent, although some elements of
the surrounding scene are not preserved
(Fig.~\ref{fig:source_correction_noise}(e)).
These results suggest that the two frequency components
contribute differently to preservation in this example.

With fixed noise, retaining the full correction preserves
recognizable cake and frosting details in the 33-step result
(Fig.~\ref{fig:source_correction_noise}(f)).
Without the correction, the result still contains detailed
texture, but the frosting and surrounding scene differ from
the source (Fig.~\ref{fig:source_correction_noise}(g)).
Thus, removing the correction does not have the same visual
effect under both noise settings.

Using all 50 steps produces a stronger green color change
across the interventions, together with larger changes to the
cake and its surroundings.
In particular, the full correction retains cake texture but
does not fully preserve the original scene in this setting.
The result without correction can also contain detailed
frosting patterns that differ from those of the source.
These comparisons show the contribution of source correction
to source detail preservation alongside the effects of the
editing interval and noise setting.

\section{Analysis of Attention Sharing}
\label{app:attention_analysis}

FlowEdit edits images using the difference between target and
source velocity predictions.
Differences in spatial organization between the two branches
can introduce changes to object structure and scene layout.
Inspired by attention replacement in ColorCtrl~\cite{yin2026colorctrl},
we share spatial attention between the branches to encourage
common spatial changes to cancel while retaining the target
color response.

\subsection{Spatial Attention Sharing}
\begin{figure}[t]
    \centering
    \includegraphics[width=\linewidth]{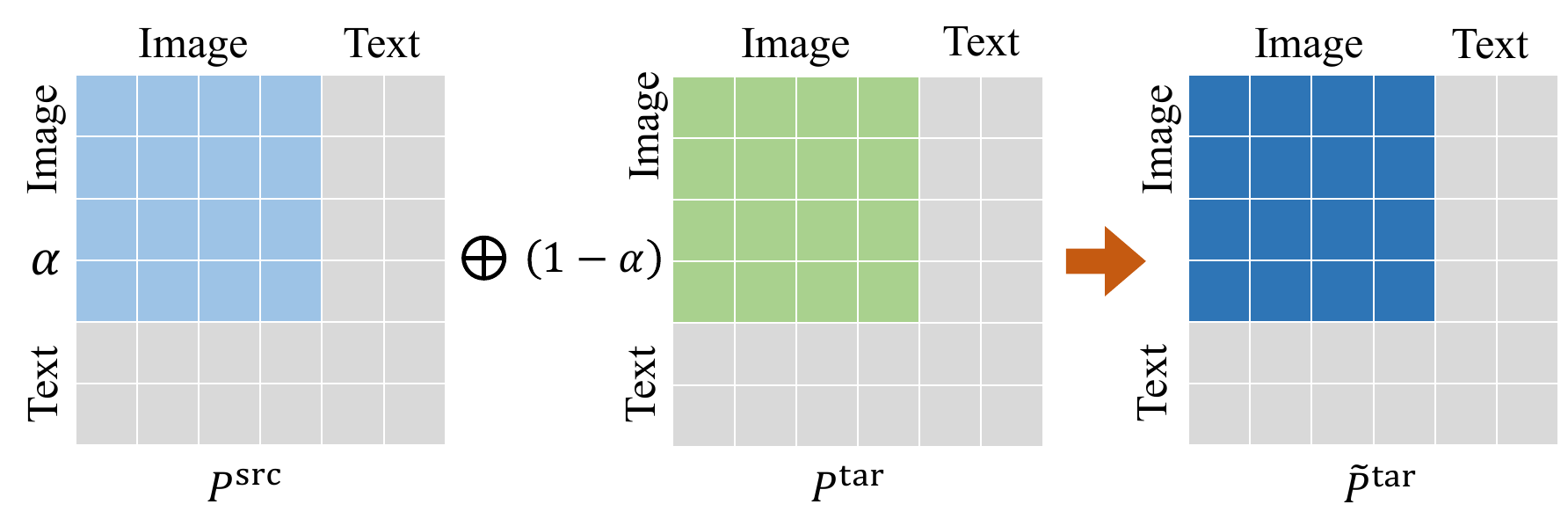}
    \caption{
        \textbf{Spatial attention sharing.}
        The colored blocks represent attention distributions over
        image tokens. The source and target distributions are blended
        to obtain the modified target distribution.
    }
    \label{fig:supp_attention_sharing}
\end{figure}

For each image token, let $P^{\mathrm{src}}$ and
$P^{\mathrm{tar}}$ denote the source and target attention
distributions over image tokens.
We blend source attention into the target branch as in
Eq.~\eqref{eq:spatial_attention_sharing} and
Fig.~\ref{fig:supp_attention_sharing}.
The difference between the blended distribution and the source
distribution is
\begin{equation}
    \widetilde P^{\mathrm{tar}}-P^{\mathrm{src}}
    =(1-\alpha)\left(P^{\mathrm{tar}}-P^{\mathrm{src}}\right).
    \label{eq:app_attention_distribution_difference}
\end{equation}
Thus, increasing $\alpha$ brings the target spatial attention
distribution closer to the source distribution.
At $\alpha=1$, the target branch uses the source distribution
for attention over image tokens.

Let $m^{\mathrm{tar}}$ be the total target attention weight on
image tokens and $V_j^{\mathrm{tar}}$ the target value feature
at image token $j$.
For a given attention operation, the change in the image
contribution to the target attention output is
\begin{equation}
    \widetilde O^{\mathrm{tar}}-O^{\mathrm{tar}}
    =\alpha m^{\mathrm{tar}}\sum_j
    \left(P_j^{\mathrm{src}}-P_j^{\mathrm{tar}}\right)
    V_j^{\mathrm{tar}}.
    \label{eq:app_attention_output_difference}
\end{equation}
Sharing changes how the target branch aggregates information
across image tokens while retaining its own value features.
\textit{It also preserves the target attention weights on text and
the total target attention weight on image tokens.}
The modified attention output is processed by the subsequent
network layers to produce the target velocity prediction.

By aligning the spatial attention distributions, sharing can
make the two branches aggregate spatial information more
similarly.
This encourages common spatial changes in their predictions to
cancel when the source velocity is subtracted from the target
velocity.
The target branch retains its own features and text condition,
which support its response to the requested color.

% Schedule the Section F figures early so they can appear near its text.
\FloatBarrier
\begingroup
\makeatletter
\advance\c@section\@ne
\makeatother
\setcounter{figure}{0}
\begin{figure*}[t]
    \centering
    \includegraphics[width=\textwidth]{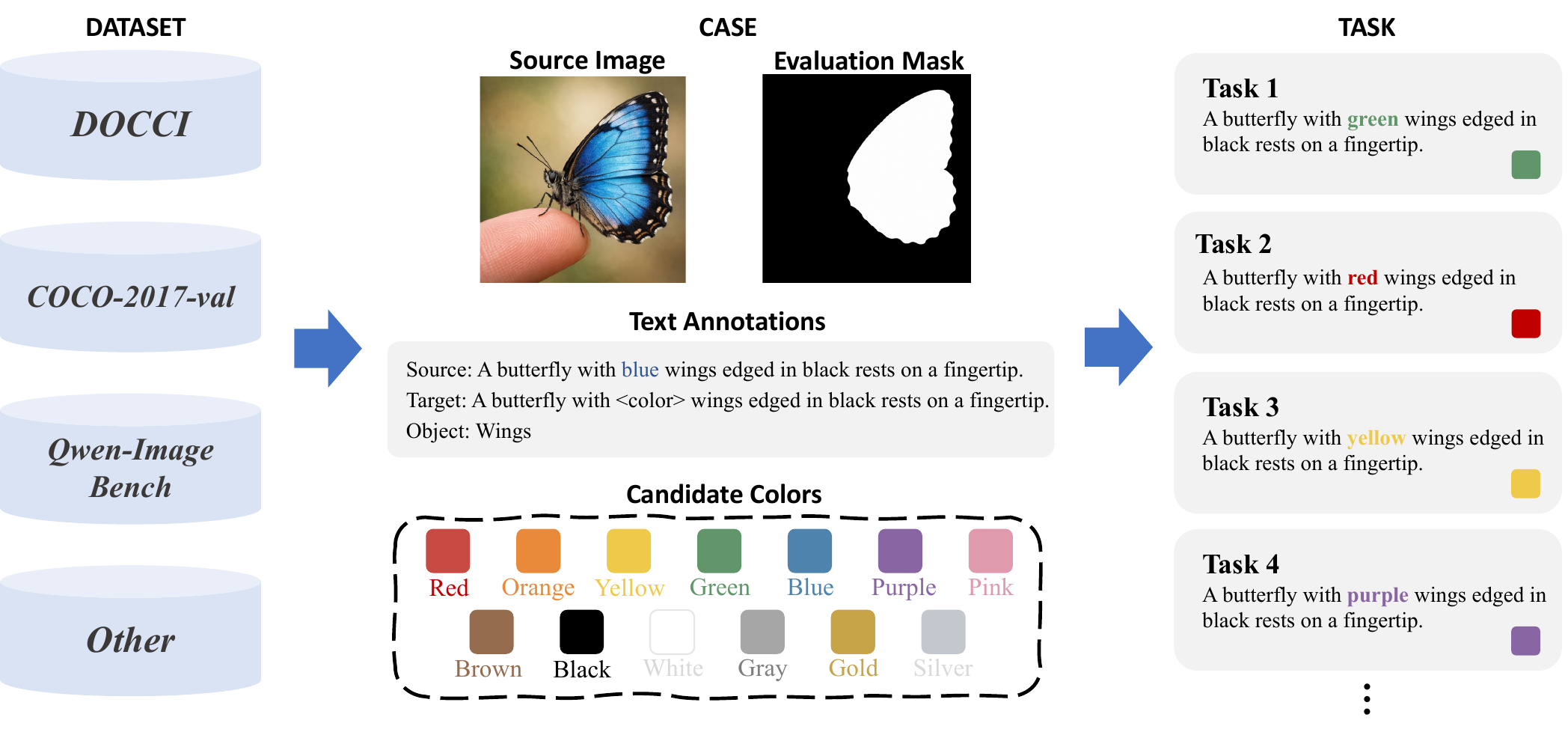}
    \caption{Illustration of Recolor-Bench task construction from a
    source image, an editing target, and selected target colors.}
    \label{fig:benchmark_construction}
\end{figure*}

\begin{figure*}[t]
    \centering
    \includegraphics[width=0.9\textwidth]{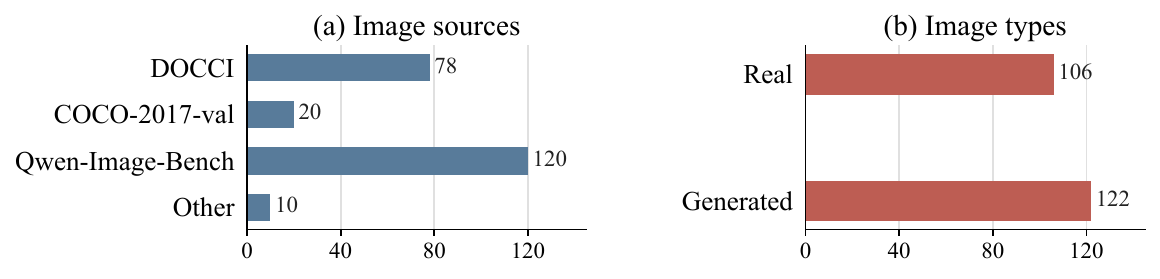}
    \caption{Source-image distribution in Recolor-Bench by
    (a) dataset and (b) image type.}
    \label{fig:benchmark_image_sources}
\end{figure*}

\endgroup

\subsection{Effect of Sharing Direction}
The source correction $r_{t_i}$ depends on the source velocity
prediction, as shown in Eq.~\eqref{eq:target_decomposition}.
For the same source input, noise sample, and condition,
sharing source attention into the target branch leaves the
source prediction unchanged and retains the source correction
at that step.
Sharing in the opposite direction modifies the source prediction
and changes the correction according to
Eq.~\eqref{eq:sharing_direction_correction}.
These effects motivate using source-to-target sharing to guide
the target branch's spatial organization while retaining the
source correction.

Figure~\ref{fig:sharing_direction} compares the two sharing
directions on cake frosting and a printed mug.
Source-to-target sharing changes the colors while preserving
the frosting texture and the musical notes.
Target-to-source sharing produces a more saturated cake color
and a sharp boundary between green and white on the mug.
These examples illustrate the effect of sharing direction on
both color change and the preservation of source details.

\section{Recolor-Bench and Evaluation Details}
\label{app:benchmark}
% The two early floats above are Figures F.1 and F.2.
\setcounter{figure}{2}

Recolor-Bench provides object-level tasks for evaluating
recoloring and source content preservation.

\subsection{Image Sources and Task Construction}

We construct Recolor-Bench from real photographs and generated
images. The photographs include images from
DOCCI~\cite{onoe2024docci} and COCO-2017-val~\cite{lin2014coco},
and the generated images include examples from
Qwen-Image-Bench~\cite{li2026qwenbench}. The benchmark also
includes a small number of images from other sources.

For each source image, we select an object or part to recolor
and define an \emph{editing case}. An image can contribute
multiple cases when it contains more than one suitable target.
Each case specifies a source description, a target description
template, a source color, and an object phrase identifying the
target. Replacing the color placeholder in the target template
with a selected target color produces a \emph{recoloring task}.
Each case can be paired with multiple target colors, allowing
different color changes to be evaluated on the same image and
object. Figure~\ref{fig:benchmark_construction} illustrates the
task construction.

\subsection{Annotation and Evaluation Regions}

We use SAM3~\cite{carion2026sam3} to generate candidate masks
for the selected objects or parts. The masks are manually
reviewed and corrected when needed, and the resulting reference
masks define the target and background regions for evaluation.
Tasks derived from the same case share its reference mask.
RecolorFlow estimates a separate mask from attention for
inference, as described in Sec.~\ref{sec:method} and
Appendix~\ref{app:implementation}.

\subsection{Dataset Statistics}

The benchmark used in our experiments contains 228 source images
and 260 editing cases, comprising 667 recoloring tasks across
13 target color categories. Most cases are paired with two or
three target colors. Green, red, and blue are the most frequent
target colors, with 193, 142, and 124 tasks, respectively.
Table~\ref{tab:benchmark_sources} reports the image and task
counts by source. Figure~\ref{fig:benchmark_image_sources}
shows the distribution of source images by source and type,
including 106 real photographs and 122 generated images.

\begingroup
\makeatletter
\advance\c@section\@ne
\makeatother
\setcounter{figure}{0}
\begin{figure*}[t]
    \centering
    \includegraphics[width=0.76\textwidth]{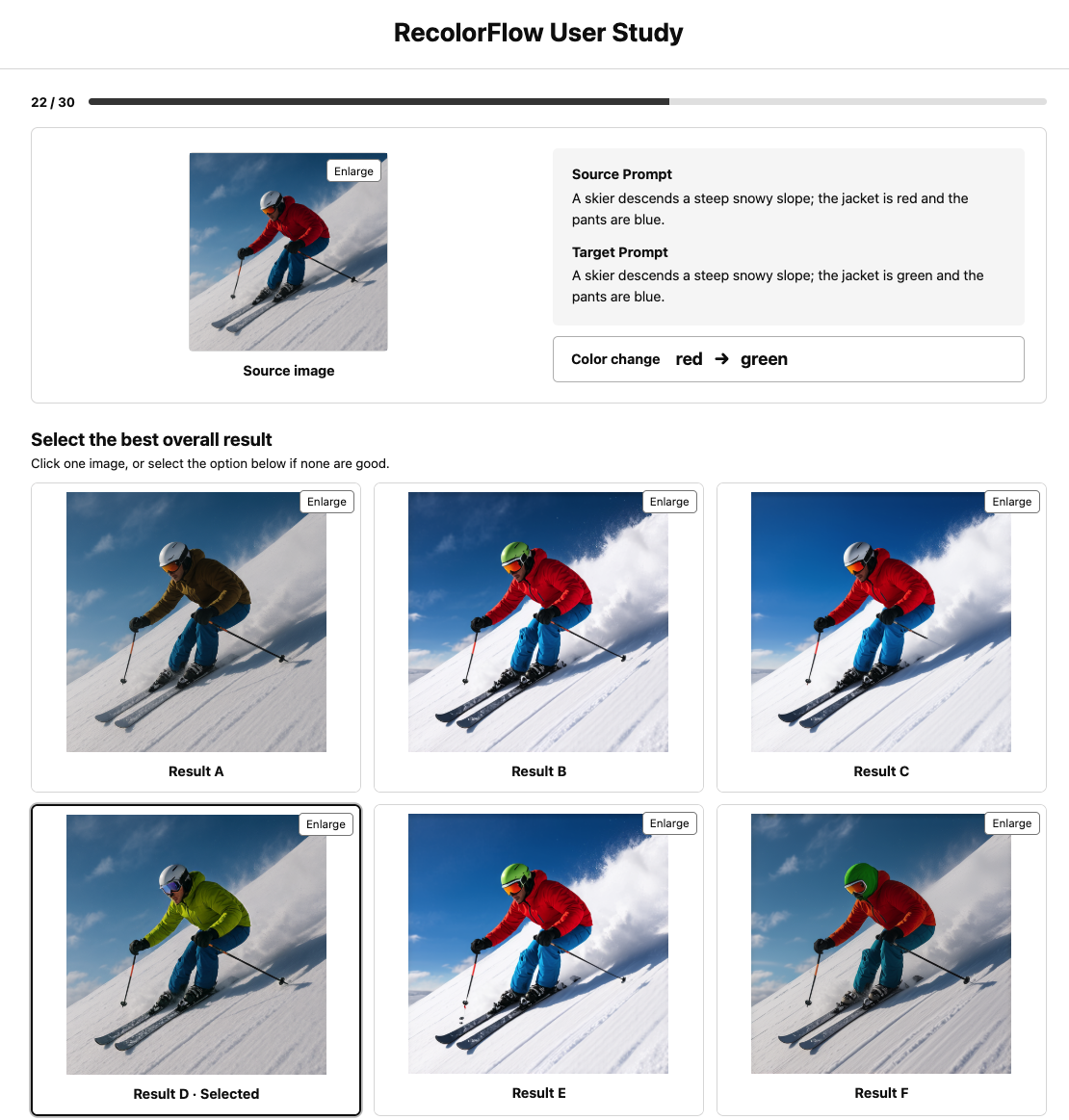}
    \caption{
        User study interface showing a source image, editing
        prompts, the requested color change, and six candidate
        results.
    }
    \label{fig:user_study_interface}
\end{figure*}
\endgroup

\subsection{Evaluation Protocol}

We evaluate all compared methods on the same recoloring tasks.
Each task provides a source image, source and target descriptions,
and an object phrase. The reference mask defines the evaluation
regions, while each method uses its own inference procedure.
The evaluation compares the edited image with the source image
and target description, without a paired target-color image.

We measure source content preservation using Canny SSIM and
background PSNR. Canny SSIM compares edge maps of the full source
and edited images, while background PSNR measures pixel similarity
outside the reference mask. Both CLIP scores use ViT-L/14 and the full target description.
For CLIP Edit, we set pixels outside the reference mask to
black. CLIP Whole uses the full edited image. Section~\ref{sec:experiments} reports the results, and
Appendix~\ref{app:user_study} describes the user study.

\section{User Study}
\label{app:user_study}
\setcounter{figure}{1}

We conduct a user study with 21 participants to assess the
overall quality of recoloring results.
For each task, the interface in
Fig.~\ref{fig:user_study_interface} presents the source image,
source and target prompts, the requested color change, and
results from six methods.
The six results are displayed in random order under labels A--F.
Participants can enlarge the source image and each result
for closer inspection.
Participants select the best overall result or indicate that
none is satisfactory.

Among the 441 selections of the six methods, RecolorFlow
receives 333 votes (75.5\%), followed by ColorCtrl with 76
votes (17.2\%).
\newpage
\section{Additional Qualitative Results}
\label{app:qualitative}

\begin{figure*}[t]
    \centering
    \setlength{\tabcolsep}{0pt}
    \hspace*{0.085\textwidth}%
    \begin{tabular}{*{7}{p{0.1307\textwidth}}}
        \centering\footnotesize\textbf{Source} &
        \centering\footnotesize\textbf{RecolorFlow} &
        \centering\footnotesize\textbf{ColorCtrl} &
        \centering\footnotesize\textbf{UniEdit-Flow} &
        \centering\footnotesize\textbf{DiTCtrl} &
        \centering\footnotesize\textbf{RF-Solver} &
        \centering\arraybackslash\footnotesize\textbf{FireFlow} \\
    \end{tabular}
    \par\vspace{2pt}
    \definecolor{fluxorange}{RGB}{190,95,15}
    \definecolor{fluxyellow}{RGB}{185,137,0}
    \definecolor{fluxgreen}{RGB}{40,135,42}
    \definecolor{fluxblue}{RGB}{35,85,175}
    \definecolor{fluxred}{RGB}{180,25,25}
    \definecolor{fluxbrown}{RGB}{130,80,35}
    \definecolor{fluxbeige}{RGB}{155,125,90}
    \setlength{\unitlength}{\dimexpr0.915\textwidth/1205\relax}
    \begin{minipage}[b]{0.085\textwidth}
        \begin{picture}(112,1023)
            \put(55,939){\makebox(0,0){\shortstack{\scriptsize\bfseries\itshape\color{fluxorange}Orange\\[-1pt]$\downarrow$\\[-1pt]\scriptsize\bfseries\itshape\color{fluxred}Red}}}
            \put(55,796){\makebox(0,0){\shortstack{\scriptsize\bfseries\itshape\color{fluxyellow}Yellow\\[-1pt]$\downarrow$\\[-1pt]\scriptsize\bfseries\itshape\color{fluxgreen}Green}}}
            \put(55,696){\makebox(0,0){\shortstack{\scriptsize\bfseries\itshape\color{fluxred}Red\\[-1pt]$\downarrow$\\[-1pt]\scriptsize\bfseries\itshape\color{fluxblue}Blue}}}
            \put(55,585){\makebox(0,0){\shortstack{\scriptsize\bfseries\itshape\color{gray}White\\[-1pt]$\downarrow$\\[-1pt]\scriptsize\bfseries\itshape\color{fluxyellow}Yellow}}}
            \put(55,434){\makebox(0,0){\shortstack{\scriptsize\bfseries\itshape\color{fluxblue}Blue\\[-1pt]$\downarrow$\\[-1pt]\scriptsize\bfseries\itshape\color{fluxgreen}Green}}}
            \put(55,261){\makebox(0,0){\shortstack{\scriptsize\bfseries\itshape\color{fluxbrown}Brown\\[-1pt]$\downarrow$\\[-1pt]\scriptsize\bfseries\itshape\color{fluxgreen}Green}}}
            \put(55,86){\makebox(0,0){\shortstack{\scriptsize\bfseries\itshape\color{fluxbeige}Beige\\[-1pt]$\downarrow$\\[-1pt]\scriptsize\bfseries\itshape\color{fluxorange}Orange}}}
        \end{picture}
    \end{minipage}%
    \includegraphics[width=0.915\textwidth]{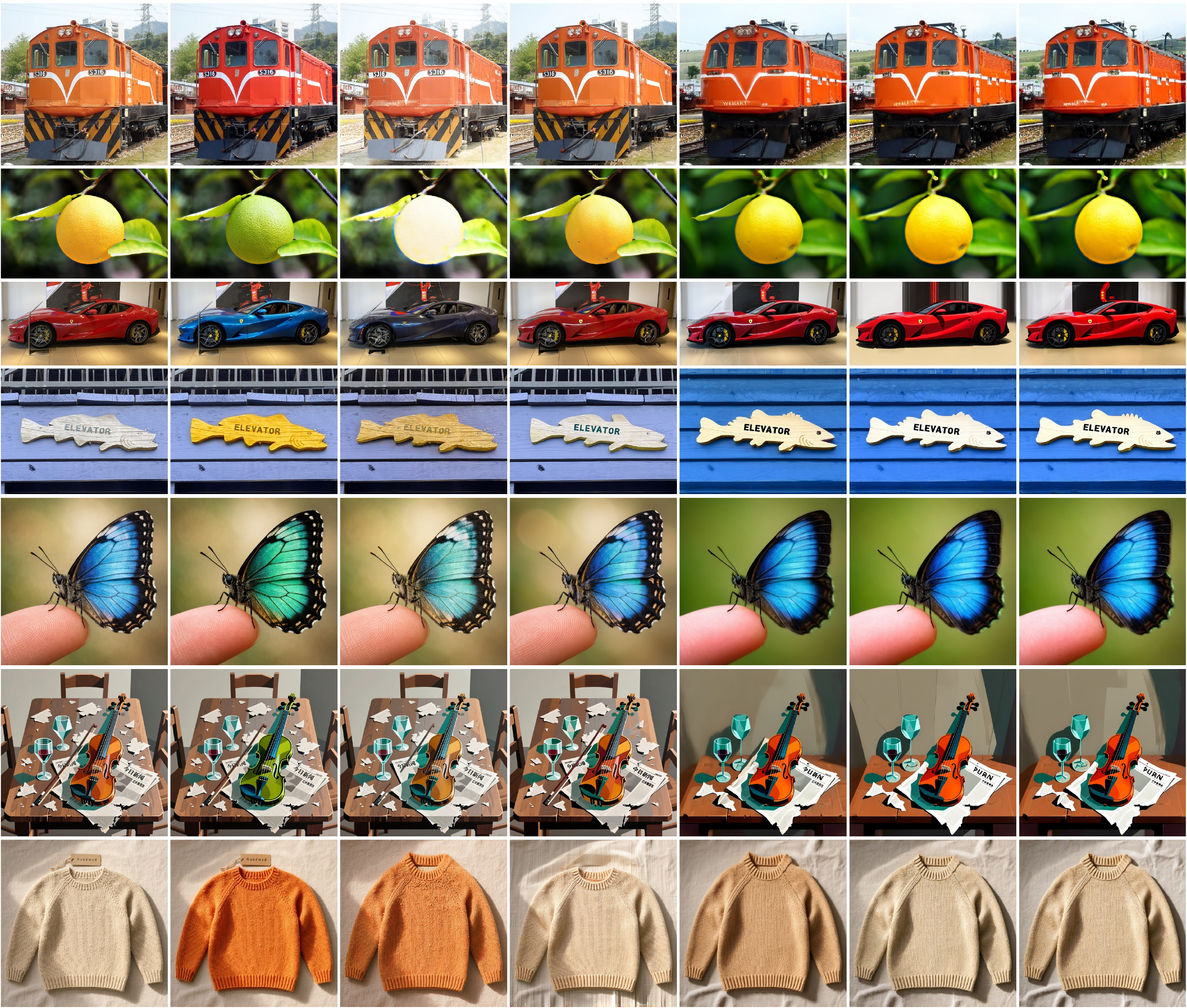}
    \caption{
        Qualitative results of RecolorFlow on Recolor-Bench using
        FLUX.1-dev.
    }
    \label{fig:supp_flux_qualitative}
\end{figure*}

\begin{figure*}[t]
    \centering
    \setlength{\tabcolsep}{0pt}
    \hspace*{0.085\textwidth}%
    \begin{tabular}{*{7}{p{0.1307\textwidth}}}
        \centering\footnotesize\textbf{Source} &
        \centering\footnotesize\textbf{RecolorFlow} &
        \centering\footnotesize\textbf{ColorCtrl} &
        \centering\footnotesize\textbf{UniEdit-Flow} &
        \centering\footnotesize\textbf{DiTCtrl} &
        \centering\footnotesize\textbf{RF-Solver} &
        \centering\arraybackslash\footnotesize\textbf{FireFlow} \\
    \end{tabular}
    \par\vspace{2pt}
    \definecolor{sdred}{RGB}{180,25,25}
    \definecolor{sdyellow}{RGB}{185,137,0}
    \definecolor{sdblue}{RGB}{35,85,175}
    \definecolor{sdgreen}{RGB}{40,135,42}
    \definecolor{sdpurple}{RGB}{120,70,150}
    \definecolor{sdbrown}{RGB}{130,80,35}
    \definecolor{sdbeige}{RGB}{155,125,90}
    \setlength{\unitlength}{\dimexpr0.915\textwidth/1025\relax}
    \begin{minipage}[b]{0.085\textwidth}
        \begin{picture}(95,1102)
            \put(47,1031){\makebox(0,0){\shortstack{\scriptsize\bfseries\itshape\color{sdred}Red\\[-1pt]$\downarrow$\\[-1pt]\scriptsize\bfseries\itshape\color{sdyellow}Yellow}}}
            \put(47,906){\makebox(0,0){\shortstack{\scriptsize\bfseries\itshape\color{sdblue}Blue\\[-1pt]$\downarrow$\\[-1pt]\scriptsize\bfseries\itshape\color{sdgreen}Green}}}
            \put(47,762){\makebox(0,0){\shortstack{\scriptsize\bfseries\itshape\color{sdgreen}Green\\[-1pt]$\downarrow$\\[-1pt]\scriptsize\bfseries\itshape\color{sdred}Red}}}
            \put(47,619){\makebox(0,0){\shortstack{\scriptsize\bfseries\itshape\color{sdblue}Blue\\[-1pt]$\downarrow$\\[-1pt]\scriptsize\bfseries\itshape\color{sdgreen}Green}}}
            \put(47,511){\makebox(0,0){\shortstack{\scriptsize\bfseries\itshape\color{sdpurple}Purple\\[-1pt]$\downarrow$\\[-1pt]\scriptsize\bfseries\itshape\color{sdred}Red}}}
            \put(47,421){\makebox(0,0){\shortstack{\scriptsize\bfseries\itshape\color{gray}White\\[-1pt]$\downarrow$\\[-1pt]\scriptsize\bfseries\itshape\color{sdred}Red}}}
            \put(47,295){\makebox(0,0){\shortstack{\scriptsize\bfseries\itshape\color{sdbrown}Brown\\[-1pt]$\downarrow$\\[-1pt]\scriptsize\bfseries\itshape\color{gray}White}}}
            \put(47,152){\makebox(0,0){\shortstack{\scriptsize\bfseries\itshape\color{gray}White\\[-1pt]$\downarrow$\\[-1pt]\scriptsize\bfseries\itshape\color{sdyellow}Yellow}}}
            \put(47,42){\makebox(0,0){\shortstack{\scriptsize\bfseries\itshape\color{sdbeige}Beige\\[-1pt]$\downarrow$\\[-1pt]\scriptsize\bfseries\itshape\color{sdyellow}Yellow}}}
        \end{picture}
    \end{minipage}%
    \includegraphics[width=0.915\textwidth]{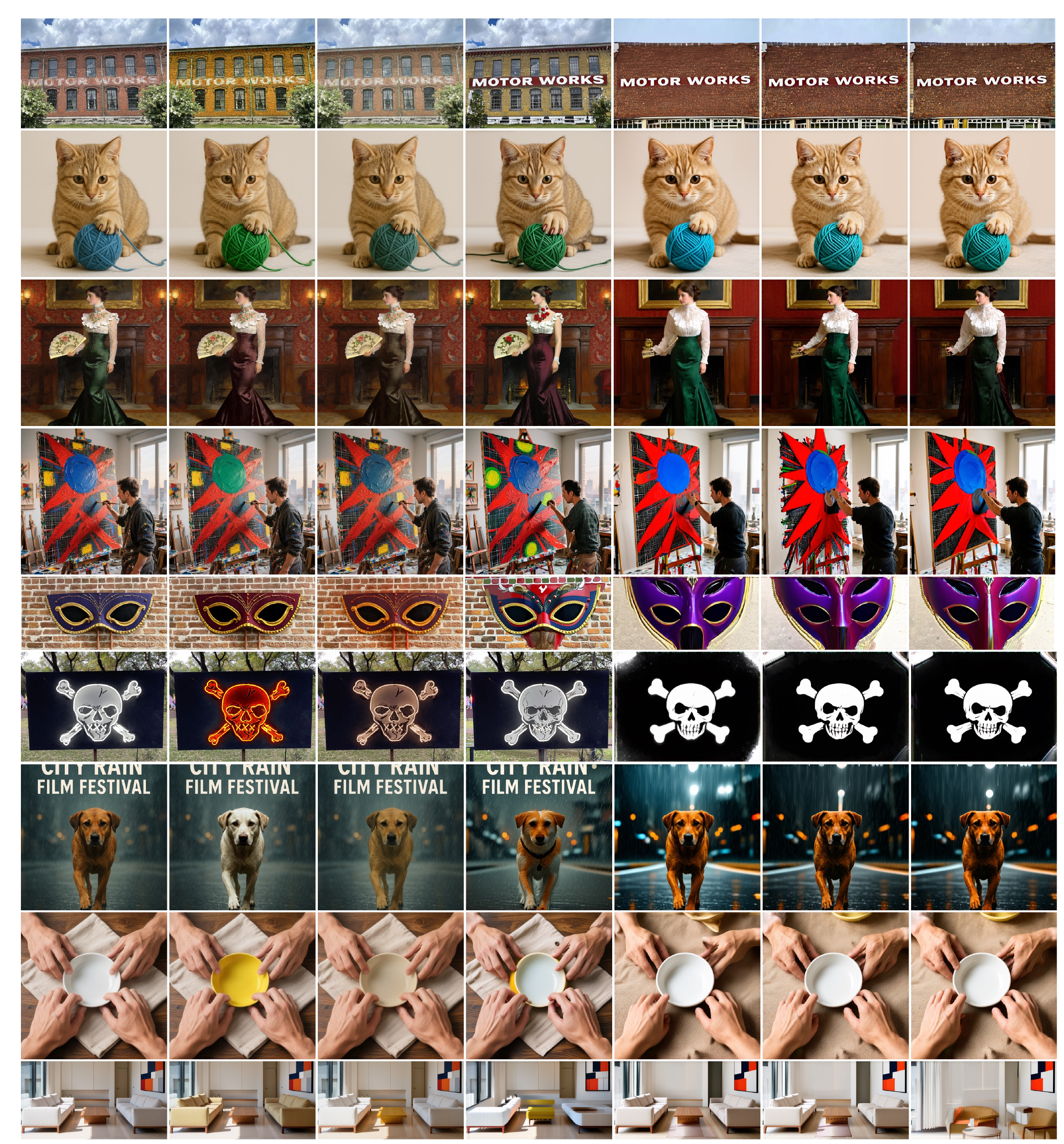}
    \caption{
        Additional qualitative comparisons on Recolor-Bench using
        SD3 Medium. 
    }
    \label{fig:supp_sd3_qualitative}
\end{figure*}

Figure~\ref{fig:supp_flux_qualitative} presents additional
qualitative comparisons on FLUX.1-dev, complementing the
SD3 results in Fig.~\ref{fig:sd3_qualitative}.
The examples cover objects with different shapes, materials,
and textures, including a locomotive, a car, a butterfly,
and a knitted sweater.
RecolorFlow changes the colors of the selected objects while
preserving details such as the locomotive markings, the car's
reflections, the butterfly's wing patterns, and the sweater's
knitted texture.
The comparisons also show how the methods differ in their
color changes and preservation of the surrounding scene.
Figure~\ref{fig:supp_sd3_qualitative} provides additional
comparisons using SD3 Medium.

